\ifdefined\pdfminorversion\pdfminorversion=7\fi
\documentclass{article}
\usepackage[preprint]{neurips_2026}
\setcitestyle{numbers,square,comma}
\usepackage[T1]{fontenc}
\usepackage{microtype}
\usepackage{amsmath,amssymb,mathtools}
\usepackage{graphicx,needspace}
\usepackage{booktabs,multirow,array}
\usepackage[font=small,labelfont=bf]{caption}
\usepackage{subcaption}
\usepackage{xcolor,colortbl}
\definecolor{pbGray}{gray}{0.39}
\definecolor{pbShade}{HTML}{EFF0F2}
\definecolor{pbGain}{HTML}{DCF0E2}
\definecolor{pbGreen}{HTML}{145435}
\DeclareCaptionLabelSeparator{paperbar}{\enspace\textbar\enspace}
\usepackage{hyperref}
\definecolor{refBlue}{HTML}{214EBA}
\hypersetup{colorlinks=true,citecolor=refBlue,linkcolor=refBlue,urlcolor=refBlue}
\usepackage[capitalize,noabbrev]{cleveref}
\DeclareMathSizes{7.8}{7.8}{5}{5}
\DeclareMathSizes{8.3}{8.3}{6}{5}
\DeclareMathSizes{8.6}{8.6}{6}{5}
\DeclareMathSizes{9.3}{9}{7}{5}
\ifdefined\pdfglyphtounicode
  \pdfglyphtounicode{uniontext}{22C3}
  \pdfglyphtounicode{parenleftbig}{0028}
  \pdfglyphtounicode{parenrightbig}{0029}
  \pdfglyphtounicode{bracketleftBigg}{005B}
  \pdfglyphtounicode{bracketrightBigg}{005D}
\fi

\DeclareMathSizes{9.5}{9}{7}{5}

\title{Self-Managing Agent Teams\\Achieve Collective Intelligence}
\author{%
  {\fontsize{9.5pt}{11pt}\selectfont
   Xinglang Zhang\textsuperscript{1,2*\textdagger}\hspace{.75em}%
   Hang Li\textsuperscript{2*}\hspace{.75em}%
   Donglin Bai\textsuperscript{2}\hspace{.75em}%
   Yiqiu Guo\textsuperscript{2,3\textdagger}\hspace{.75em}%
   Xueting Han\textsuperscript{2\textdaggerdbl}\hspace{.75em}%
   Jing Bai\textsuperscript{2}}\\[3pt]
  {\normalfont\small
   \textsuperscript{1}Huazhong University of Science and Technology\hspace{.65em}%
   \textsuperscript{2}Microsoft Research Asia\hspace{.65em}%
   \textsuperscript{3}Fudan University}\\[2pt]
  {\normalfont\small Correspondence:
   \href{mailto:chrihan@microsoft.com}{\texttt{chrihan@microsoft.com}}}\\[2pt]
  {\normalfont\small Code will be released at \url{https://github.com/microsoft/SMAT}.}%
}
\hypersetup{pdfauthor={Xinglang Zhang, Hang Li, Donglin Bai, Yiqiu Guo, Xueting Han, Jing Bai}}
\begin{document}
\maketitle
\begingroup
\renewcommand{\thefootnote}{}
\footnotetext[0]{%
  \fontsize{8pt}{9.5pt}\selectfont
  \textsuperscript{*}\,Equal contribution.\quad
  \textsuperscript{\textdagger}\,Work done during an internship at MSRA.\quad
  \textsuperscript{\textdaggerdbl}\,Corresponding author and project lead.}
\endgroup

\begin{abstract}
Teams of language model agents promise \textbf{Collective Intelligence}: achieving together what independent agents cannot at the same cost.
For a team, intelligence lies as much in organizing the work as in doing it. Yet most multi-agent systems hand the work to the whole team but leave the organizing to a single mind: a designer who fixes roles, team size, or information flow in advance, or an orchestrator who decides for everyone. In long-horizon tasks, organizing outgrows a single mind just as the work does: the right organization shifts with progress that no designer can foresee and no orchestrator can follow. We introduce \textbf{Self-Managing Agent Teams (SMAT)}, in which organizing, like the work itself, belongs to the whole team.
Every member holds equal authority to shape the team, deciding when members join, pause, resume, and leave. Every member can also change what the team knows, curating shared context to keep it current.
Across ProgramBench, SWE-sweep, and Terminal-Bench~4.1, SMAT surpasses independent runs in aggregate as well as orchestrator-led and fixed-size decentralized teams at no greater cost, beating 32-agent teams by 8.9 points at 43\% lower cost on ProgramBench. 
To test whether agent teams can surpass in hours what human experts build over years, we tasked SMAT with building an SMT solver from scratch: in three hours, it outscored all five SMT-COMP~2026 track winners with up to 147 active agents.
As members reorganize the team to fit the work and in turn reshape the work to fit the team, SMAT shows that \emph{collective intelligence emerges when organizing becomes as collective as the work itself}.

\end{abstract}
\begin{figure*}[t]
  \centering
  \includegraphics[width=\linewidth]{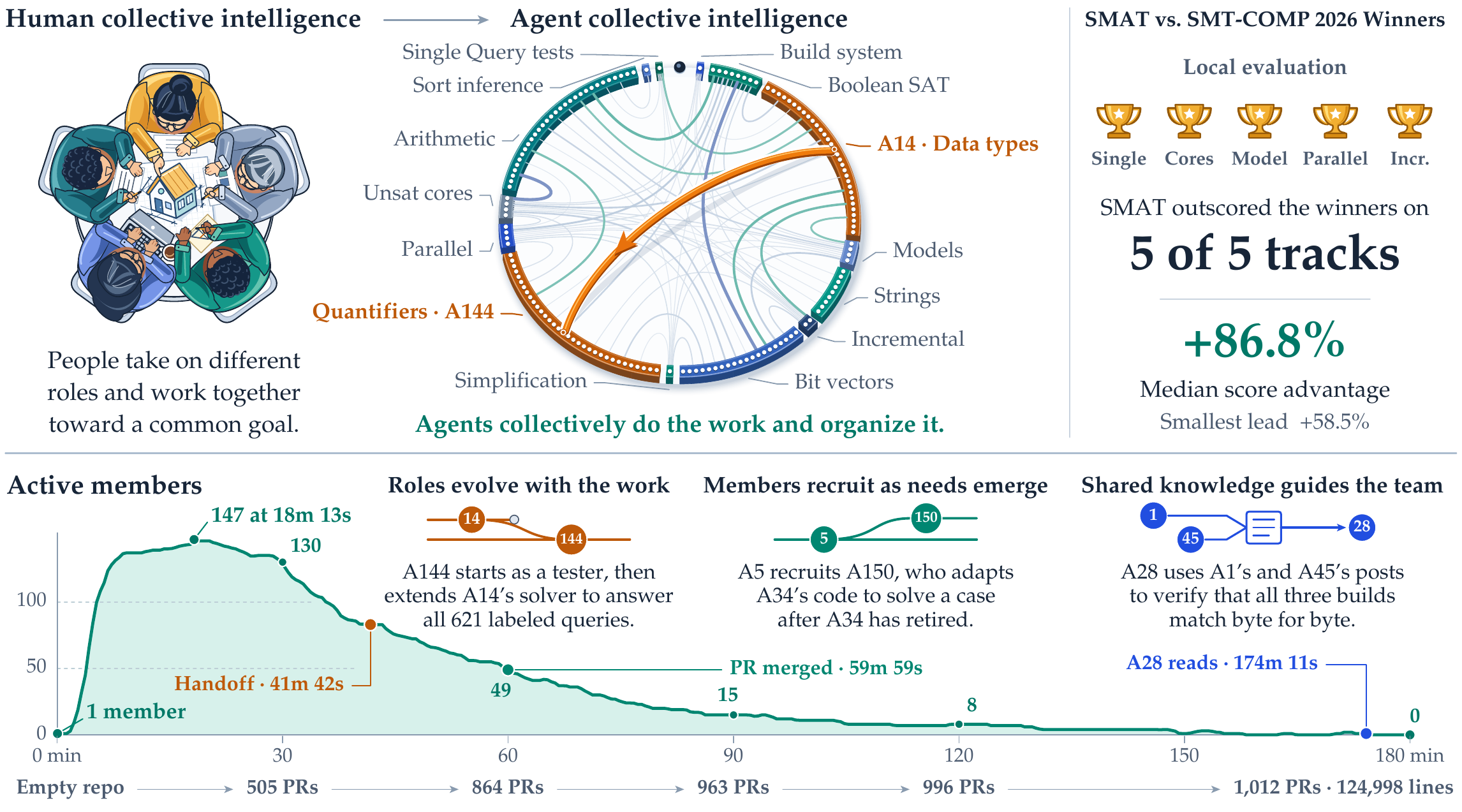}
  \caption{\textbf{SMAT grew from one agent to a peak of 147 active agents.}
  Starting from an empty repository, SMAT built an SMT solver within 3 hours.
  In our local evaluation on the same machine with identical inputs and time limits,
  \textbf{SMAT's solver outscored the SMT-COMP 2026 winners on all five tracks},
  with a median score advantage of 86.8\%.
  Appendix~\ref{app:smt-solver} provides the experimental setup and detailed results.}
  \label{fig:smat-collective-intelligence}
\end{figure*}

\section{Introduction}\label{sec1:introduction}
\begingroup
\linespread{0.97}\selectfont
\setlength{\textfloatsep}{10pt plus 1pt minus 2pt}
\setlength{\parskip}{4pt plus 1pt minus 1pt}
Artificial intelligence is becoming collective, as human intelligence has long been. The work we entrust to AI has grown from tasks a single person can finish in an afternoon to problems that occupy groups of experts for years or generations. In eleven days, a team of agents produced the first complete computer-checked proof of Fermat's Last Theorem, a formalization expected to take years~\citep{anthropic2026fermat}. OpenAI reported that a team of some ten thousand agents had resolved the Navier–Stokes Millennium Prize Problem, open for nearly a century~\citep{openai2026navierstokes}. The AI we turn to for our most ambitious work will likely be a team, not a single mind. 
Such teams promise collective intelligence: outperforming independent agents at the same cost~\citep{he2026recursive}.

Yet simply putting more agents on a problem does not make a capable team. Without sound organization, agents duplicate one another's work, overwrite shared progress, or spend their turns reading noise. At equal cost, many multi-agent systems fail to beat either a single agent given more tokens~\citep{tran2026singleagent} or parallel independent runs combined by voting or selection~\citep{choi2025debate,he2026recursive}, whereas teams organized to fit the task can surpass both~\citep{pappu2026selforganizing}. What turns a crowd of agents into a capable team is how they coordinate. For a team, intelligence lies as much in organizing the work as in doing it.

Prevailing multi-agent systems, however, hand the work to the whole team while leaving the organizing to a single mind. Some settle the organization before the work begins, fixing roles, team size, or information flow by design~\citep{hong2023metagpt,qian2024chatdev,mao2026delm,zhan2026agensh,wang2026parallelteams} or freezing a structure searched or learned offline~\citep{zhuge2024gptswarm,pappu2026selforganizing}. Others centralize it during the work, routing decisions for everyone through one orchestrator~\citep{fourney2024magenticone,chi2025organization,kimi2026k25}. The work becomes collective; the organizing does not.

In long-horizon tasks, organizing can outgrow a single mind just as the work does. What the team needs shifts with progress no designer can foresee: breakthroughs open parallel work for more agents, finished paths call for fewer, and new findings leave earlier shared context stale. Nor can one orchestrator keep up. As the work spreads across the team, so does the knowledge needed to organize it: the member that finishes a module or hits a dead end sees first what should change,
yet has no authority to reorganize, leaving every move to the orchestrator who is further from the details and burdened with aggregating updates from everyone at once.
To adapt as the task demands, the agents doing the work must be able to manage the team themselves.

We introduce \emph{Self-Managing Agent Teams} (SMAT), in which organizing, like the work itself, belongs to the whole team. Rather than fixing roles, team size, or topologies in a harness or centralizing control in an orchestrator, SMAT entrusts team management to the models themselves: every member holds equal authority to change \emph{who is on the team} and \emph{what the team knows}. Whoever first sees a breakthrough or a dead end can act on it directly, recruiting peers to build on new progress, waiting on a dependency, waking a teammate, or retiring when its own part is done. To keep shared context current as work changes hands, members maintain a searchable board where they share findings, revise earlier posts in place, and prune what has gone stale. Recruits join with the same authority as their recruiters: every new member adds another mind to do the work and to organize it, so the team's capacity to manage itself grows with the team.

We test whether SMAT achieves collective intelligence across three task structures: at no greater cost, can one team surpass even the combined successes of independent runs? On \emph{tightly coupled} rebuilds of the five hardest ProgramBench programs~\citep{yang2026programbenchlanguagemodelsrebuild}, a single SMAT program exceeds the union of sixteen runs (Union@16) within each task's budget by 8.4~points on average at 35\% lower cost, lifting the hardest, FFmpeg, from 18.7\% to 48.7\%. Self-management also beats running longer or adding agents: SMAT overtakes 24-hour single-agent and orchestrator-led runs in 75~minutes at lower cost, and outperforms fixed 32-agent Agensh teams by 8.9~points on average at 43\% lower cost. At no greater cost, SMAT also beats Union@20 and 20-agent teams on \emph{loosely coupled} SWE-sweep~\citep{lieret2026swesweep,swesweep_multiagent}, and pass@$k$ on \emph{largely sequential} Terminal-Bench~4.1~\citep{merrill2026terminalbench,Marten_Terminal-Bench_2026}, where fixed 2-agent teams~\citep{mao2026delm,zhan2026agensh} trail.

How does self-management unlock collective intelligence? As tasks unfold, teams adapt their size and structure to changing demands, while revising or pruning outdated notes keeps shared knowledge current and cuts conflicts. Execution traces show that when work exposes gaps left unclaimed by fixed-size decentralized teams or missed by orchestrators, SMAT members immediately recruit peers to fill them. Going further, a team can change the structure of the work to suit how it collaborates: spotting a bottleneck on FFmpeg, one agent proactively built a plugin interface that opened the way for current and future peers to collaborate at scale. \emph{A self-managing team reorganizes to fit the work, and can in turn reshape the work to fit the team.}

Can a self-managing team tackle problems that occupy human experts for years? Starting from one agent, SMAT built an SMT solver from scratch in three hours that outscored all five SMT-COMP~2026 track winners in local evaluation (Figure~\ref{fig:smat-collective-intelligence}), with 50 of 150 members recruiting peers. Because every member is also an organizer, the capacity to organize grows with the team: \emph{collective intelligence emerges when organizing becomes as collective as the work itself.}

\par\endgroup

\begingroup
\linespread{0.97}\selectfont
\setlength{\parskip}{3pt plus 1pt minus 1pt}
\setlength{\textfloatsep}{10pt plus 2pt minus 2pt}
\section{Self-Managing Agent Teams}\label{sec:smat}
\subsection{From Collective Work to Collective Organizing}
\label{sec:smat-state}
\begin{figure}[!htbp]
\centering
\includegraphics[width=0.98\linewidth]{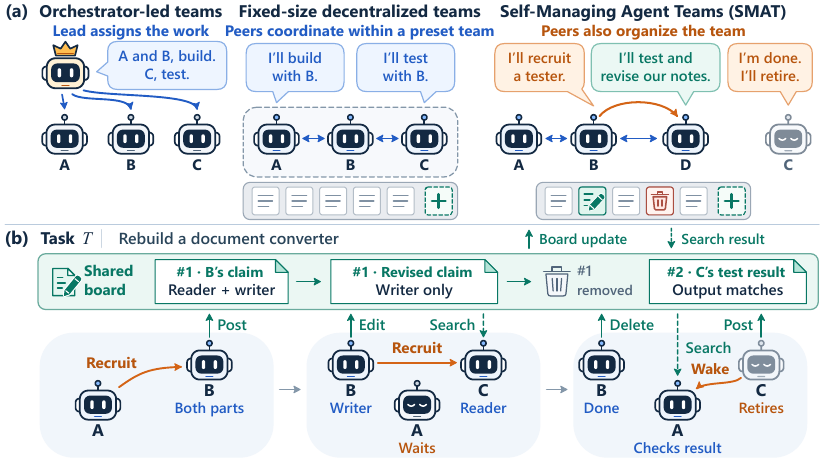}
\caption{\textbf{From collective work to collective organizing.}
\textbf{(a)} In orchestrator-led teams, a lead agent assigns the work; in fixed-size decentralized teams, peers coordinate the work within a preset team. In SMAT, peers also organize the team, with equal authority to shape team structure and curate shared knowledge.
\textbf{(b)} As the work evolves, the team reorganizes itself and keeps shared context current. A recruits B, who in turn recruits C. When duties shift, B narrows claim \#1 and withdraws it once done, while C's result \#2 remains available to A after C retires.}
\label{fig:smat-overview}
\end{figure}

Organizing a team is part of solving a complex task. Orchestrator-led multi-agent systems leave this job to a single lead agent, while fixed-size decentralized systems~\citep{mao2026delm,zhan2026agensh} let peers coordinate the work within a preset team. Yet as discoveries emerge during the work, the team itself needs to change: new dependencies call for extra teammates, finished paths call for fewer, and fresh evidence leaves earlier shared knowledge stale. Because the agents doing the work see these needs first, they should be able to act on them directly. SMAT therefore extends peer autonomy from coordinating the work to organizing the team (Figure~\ref{fig:smat-overview}a).

\paragraph{Every member is an organizer.} 
Every member, including each new recruit, holds the same organizational authority. A recruit joins as an equal peer: it can work directly with any teammate, recruit others in turn, and continue after its recruiter retires. Members on different subtasks can thus organize the team in parallel, without routing decisions through one coordinator. Because each recruit is also an organizer, growing the team scales its capacity both to do the work and to organize it.

\paragraph{Unlocking model agency in team management.} As models grow more capable, rigid presets such as fixed roles, workflows, or team sizes increasingly hold them back. Rather than hard-coding these choices, SMAT provides general operations that give models broad control over two core aspects of the team: \emph{team structure}, deciding who participates at each stage, and \emph{shared context}, keeping shared knowledge up to date.
Both evolve together as the task progresses (Figure~\ref{fig:smat-overview}b).
Given a task $T$, an initial team, and resource limits, the harness enforces those limits and executes the operations members choose, leaving organizational decisions to the models themselves.

\subsection{Self-Managing Team Structure}
\label{sec:smat-membership}

How many collaborators can contribute effectively varies across tasks and across stages of a task. Rather than fixing team size in advance, SMAT lets members adapt team size and structure dynamically as the work unfolds. It provides four lifecycle operations that give peers direct control over who is on the team (\emph{recruit}, \emph{retire}) and who is currently active (\emph{wait}, \emph{wake}). See Appendix~\ref{app:smat-api} for details.

\paragraph{Adapting team size and structure.} Any active member that uncovers new work can \emph{recruit} a peer to take it on without pausing its own work or waiting for others to claim it. The recruiter supplies a handoff note describing the subtask and chooses whether the new peer inherits a copy of its private context or starts a fresh session. As recruits bring in further peers, the team expands naturally around harder subtasks. Conversely, keeping everyone on the team after most subtasks finish wastes budget, duplicates work, and creates conflicts. Each member therefore decides for itself when to \emph{retire}, permanently leaving the team and releasing its open claims while its completed work and board notes remain available to others.

\paragraph{Managing member activity.} A member that is temporarily blocked or has no immediate work, yet may be needed later, can choose to \emph{wait} rather than retire. Waiting suspends the member without further model calls while preserving its private context; it resumes when a teammate calls \emph{wake} for newly ready or urgent work, or when its set wait time ends.

\subsection{Self-Managing Team Context}
\label{sec:smat-context}

In decentralized teams, members rely on a shared board to coordinate their work~\citep{mao2026delm,zhan2026agensh}. As teams grow and tasks run longer, append-only boards accumulate outdated notes and bury newer updates, causing duplicate work and conflicts. Existing context management~\citep{shao2026context} targets each agent's private context, yet revising it for one member cannot stop teammates from reading stale notes on the board. SMAT therefore lets teammates jointly maintain the shared board, providing four operations to publish and find notes (\emph{post}, \emph{search}) and keep them current (\emph{edit}, \emph{delete}). See Appendix~\ref{app:smat-api}.

\paragraph{Keeping shared context current.}
Members \emph{post} notes to claim tasks, record interface agreements, and share technical findings and completed work. Many notes expire as the work moves forward---for example, a task claim becomes outdated as soon as duties shift or finish. Others, such as test results, stay useful to members even after their authors retire. Because those doing the work often spot outdated notes first, SMAT lets any member \emph{edit} a note in place or \emph{delete} it from future searches.

\paragraph{Bringing shared context into private contexts.}
When members \emph{search} the shared board, SMAT appends the latest versions of matching notes to their private contexts. A single correction on the board can thus change what all later readers retrieve without invalidating their cached prefixes.
We also explored letting members edit their private contexts directly, but on long-horizon tasks, editing earlier turns can reduce KV cache reuse and increase inference cost. When subtasks are tightly coupled, even editing recent turns risks losing details needed later, causing members to recheck their workspace and team state.

\par\endgroup

\section{Experiments}\label{sec:experiments}
\begingroup
\linespread{.966}\selectfont
\setlength{\parskip}{3pt plus 1pt minus 1pt}
\begingroup
\setlength{\parskip}{5pt plus 1pt minus 1pt}
\subsection{Experimental Setup}
\label{sec:setup}
\paragraph{Tasks.}
We evaluate SMAT on three
agent benchmarks that vary in how much work can proceed in parallel
and how strongly subtasks depend on one another.
\mbox{\textbf{(i) Tightly coupled parallel tasks.}}
ProgramBench~\citep{yang2026programbenchlanguagemodelsrebuild}
asks agents to reconstruct software from scratch using only
a reference executable and its documentation, with Internet access disabled.
Agents can develop components in parallel, but they must integrate them
into a single working program.
We evaluate the five hardest of ProgramBench's 200 tasks,
\mbox{FFmpeg}~\citep{ffmpeg2026github}, PHP~\citep{php2026github},
\mbox{GROMACS}~\citep{gromacs2026github}, Pandoc~\citep{pandoc2026github},
and Ctags~\citep{ctags2026github}. These programs have the lowest
mean test pass rates across models in the
\href{https://programbench.com/extended/}{official extended results}.
\mbox{\textbf{(ii) Loosely coupled parallel tasks.}}
SWE-sweep~\citep{lieret2026swesweep} asks agents to find and fix bugs
without issue descriptions. We evaluate 948 hidden bugs across the same
five repositories as the official multi-agent study~\citep{swesweep_multiagent}.
Agents can fix different bugs in parallel but must avoid duplication and conflicts.
\mbox{\textbf{(iii) Largely sequential tasks.}}
Terminal-Bench 4.1~\citep{Marten_Terminal-Bench_2026} requires agents to work in live terminal environments,
where later actions often depend on the state established by earlier ones.
This tests whether teams can recognize when additional collaborators would help.
We evaluate 56 of the 66 tasks. In Appendix~\ref{app:tb-selection}, we
list the ten tasks excluded because of GPU requirements, safety concerns,
or issues with task specifications or grading. We also investigate whether SMAT can outperform human teams by building an SMT solver from scratch (Section~\ref{sec:smt-case} and Appendix~\ref{app:smt-solver}).

\paragraph{Evaluation Metrics.}
We report the hidden test pass rate on ProgramBench and the fraction of bugs fixed (Fix Rate) on SWE-sweep. On Terminal-Bench, Avg.~Acc.\ measures the fraction of tasks solved. Beyond task performance, we report wall-clock time and total token cost across all agents.

\paragraph{Measuring collective intelligence.}
Given \(k\) independent attempts, Mean@\(k\) reports their average score, Vote@\(k\) selects one attempt by behavioral agreement, and Best@\(k\) reports the highest individual score. For binary task outcomes, this corresponds to pass@\(k\), the fraction of tasks solved by at least one attempt. Even the best program can miss tests that others pass. \emph{Can a team surpass the combined successes of all \(k\) attempts?} On ProgramBench and SWE-sweep, Union@\(k\) credits every distinct test passed or bug fixed by any attempt, even if no single solution achieves them all. \textbf{In this work, we take surpassing pass@\(k\) or Union@\(k\) at no greater cost as evidence of collective intelligence.}

\paragraph{Baselines.}
We compare SMAT with four types of baselines to evaluate its effectiveness.

\noindent\textbf{(i) Single agent.}
On ProgramBench, one agent runs for 24 hours. On SWE-sweep, Serial~$\times$20~\citep{swesweep_multiagent} runs one agent for 20 successive attempts, preserving code changes but resetting context each time.

\noindent\textbf{(ii) Independent parallel agents.} We run $k$ independent attempts per task and sum their costs. We use $k=16$ on ProgramBench and $k=20$ on SWE-sweep. For each Terminal-Bench task, we set $k$ by rounding up SMAT's time-averaged number of working agents.

\noindent\textbf{(iii) Orchestrator-led teams.} On ProgramBench, Copilot Native Subagents~\citep{github_copilot_subagents} uses a lead agent to delegate subtasks and integrate their results within 24 hours.

\noindent\textbf{(iv) Other decentralized teams.}
We use Agensh~\citep{zhan2026agensh} (fixed at 4, 16, or 32 agents) on ProgramBench and Mini-swarm~\citep{swesweep_multiagent} with and without context compaction on SWE-sweep. On Terminal-Bench, both Agensh and DeLM~\citep{mao2026delm} use two agents, matching SMAT's mean concurrency rounded up.

\paragraph{Implementation Details.}
We run \mbox{GPT-6.2-sol} through Copilot on ProgramBench and Terminal-Bench 4.1, with \texttt{high} and \texttt{max} reasoning effort, respectively. On ProgramBench, we allow three hours per attempt for SMAT, Agensh, and independent agents. On Terminal-Bench, we run three rounds of evaluation under each task's prescribed time limit. On SWE-sweep, we use the published baseline results~\citep{swesweep_multiagent} and run SMAT with \mbox{GPT-6.1-sol} (\texttt{xhigh}) through mini-swe-agent~\citep{yang2024sweagent} for two hours per repository. See Appendix~\ref{app:implementation} for resource limits and context compaction settings.

\Needspace{12\baselineskip}
\begingroup
\linespread{1.06}\selectfont
\setlength{\intextsep}{7pt plus 1pt minus 2pt}
\setlength{\parskip}{5pt plus 1pt minus 1pt}
\subsection{Main Results on ProgramBench}
\label{sec:pb-results}
\textbf{SMAT can achieve collective intelligence.} Within the cost of sixteen independent runs, a single SMAT program beats Best@16 on all five tasks and even surpasses Union@16 on four. Union@16 sets an empirical upper bound on what pooling the successes of all parallel runs can achieve. SMAT exceeds this bound by 8.36 percentage points on average at 35.1\% lower total cost (Table~\ref{tab:programbench}). The largest gain comes on FFmpeg, the hardest program for independent agents. As Figure~\ref{fig:pb-cost} shows, doubling the number of independent runs from eight to sixteen raises expected coverage from 17.76\% to just 18.68\%. SMAT reaches a striking 48.67\% at comparable cost.

\textbf{SMAT surpasses both 24-hour baselines within 75 minutes.} This holds across all five tasks (Figure~\ref{fig:pb-time} and Table~\ref{tab:pb-75min} in Appendix~\ref{app:pb}). SMAT leads Single Agent by 16.12 percentage points in mean pass rate while spending 25.7\% less overall. Even against Native Subagents, which can delegate work in parallel, SMAT leads by 11.94 points at 44.1\% lower total cost.

\Needspace{.6\textheight}
\begin{table}[!htbp]
\centering
\caption{\textbf{ProgramBench results.}
Per-task costs are shown in gray. Arrows show changes in pass rate (percentage points) and total cost (USD) relative to Union@16.
For each method and task, \emph{within budget} refers to the checkpoint whose cost is closest to the Union@16 budget without exceeding it.
SMAT trails Union@16 only on GROMACS, where we find that a flaw in the task specification limited SMAT's progress (Appendix~\ref{app:gromacs}).
}
\label{tab:programbench}
\fontsize{8.6}{10.2}\selectfont
\setlength{\tabcolsep}{0pt}
\renewcommand{\arraystretch}{1.10}
\setlength{\aboverulesep}{1.6pt}
\setlength{\belowrulesep}{1.6pt}
\newcommand{\minor}[1]{{\fontsize{6.4}{7}\selectfont\textcolor{pbGray}{#1}}}
\newcommand{\pair}[2]{\makebox[20pt][r]{#1}\hspace{1.3pt}\makebox[18pt][l]{\minor{(\$#2)}}}
\definecolor{pbUp}{HTML}{007A4D}
\definecolor{pbDown}{HTML}{9C4936}
\newcommand{\pbDelta}[2]{\scalebox{.95}{\fontsize{8}{9}\selectfont\sffamily\bfseries\boldmath$#1$\,#2}}
\newcommand{\gain}[1]{\cellcolor{pbGain}\textcolor{pbUp}{\pbDelta{\uparrow}{#1}}}
\newcommand{\loss}[1]{\cellcolor{pbDown!6}\textcolor{pbDown}{\pbDelta{\downarrow}{#1}}}
\newcommand{\saving}[1]{\textcolor{pbUp}{\scalebox{.95}{\fontsize{8}{9}\selectfont\bfseries\boldmath$\downarrow$\,\$#1}}}
\newcommand{\comparison}[1]{\hspace{1.5pt}\textbf{#1}}
\newcolumntype{P}{w{l}{103pt}*{4}{w{c}{43pt}}w{c}{48pt}w{c}{33pt}w{c}{40pt}}
\begin{tabular}{P}
\toprule
\multirow{2}{*}{\hspace{1.5pt}\textbf{Method}} &
\multicolumn{5}{c}{\textbf{Hidden test pass rate} (\%) $\uparrow$} &
\multicolumn{2}{c}{\textbf{Overall}} \\
\cmidrule(l{2pt}r{3pt}){2-6}\cmidrule(l{3pt}r{1pt}){7-8}
& \textbf{PHP} & \textbf{Pandoc} & \textbf{Ctags} & \textbf{FFmpeg} & \textbf{GROMACS} & \textbf{Avg.} & \textbf{Cost (\$)} \\
\midrule
\hspace{1.5pt}Single Agent \minor{(24 h)} & \pair{49.57}{204} & \pair{73.76}{201} & \pair{79.05}{230} & \pair{15.82}{154} & \pair{40.11}{239} & 51.66 & 1,029 \\
\midrule
\multicolumn{8}{l}{\hspace{1.5pt}\textit{Independent parallel agents} \minor{(16 runs, 3 h each)}}\\
\hspace{1.5pt}Mean@16 & \pair{42.50}{437} & \pair{44.89}{199} & \pair{63.74}{462} & \pair{14.91}{194} & \pair{34.41}{569} & 40.09 & \multirow{3}{*}{1,861} \\
\hspace{1.5pt}Best@16 & \pair{67.19}{437} & \pair{47.43}{199} & \pair{69.44}{462} & \pair{16.21}{194} & \pair{38.74}{569} & 47.80 & \\
\hspace{1.5pt}Union@16 & \pair{84.00}{437} & \pair{74.36}{199} & \pair{87.69}{462} & \pair{18.68}{194} & \pair{\textbf{50.49}}{569} & 63.04 & \\
\midrule
\multicolumn{8}{l}{\hspace{1.5pt}\textit{Orchestrator-led teams} \minor{(24 h)}}\\
\hspace{1.5pt}Native Subagents & \pair{51.42}{254} & \pair{78.04}{252} & \pair{79.23}{312} & \pair{32.03}{197} & \pair{38.49}{353} & 55.84 & 1,368 \\
\midrule
\multicolumn{8}{l}{\hspace{1.5pt}\textit{Decentralized teams} \minor{(3 h)}}\\
\hspace{1.5pt}Agensh $N{=}4$ & \pair{35.96}{103} & \pair{60.55}{76} & \pair{68.73}{126} & \pair{19.27}{66} & \pair{41.33}{134} & 45.17 & 504 \\
\hspace{1.5pt}Agensh $N{=}16$ & \pair{83.00}{469} & \pair{74.74}{313} & \pair{82.29}{301} & \pair{18.68}{307} & \pair{44.57}{508} & 60.65 & 1,897 \\
\hspace{1.5pt}Agensh $N{=}32$ \minor{(3 h)} & \pair{86.74}{582} & \pair{80.13}{741} & \pair{83.79}{456} & \pair{25.55}{638} & \pair{44.49}{634} & 64.14 & 3,051 \\
\hspace{1.5pt}Agensh $N{=}32$\hspace{1.5pt}\minor{(within budget)} & \pair{83.06}{405} & \pair{74.20}{177} & \pair{83.79}{456} & \pair{22.62}{132} & \pair{44.49}{505} & 61.63 & 1,675 \\
\rowcolor{pbShade}
\hspace{1.5pt}\textbf{SMAT} \minor{(3 h)} & \pair{\textbf{90.48}}{370} & \pair{\textbf{85.40}}{368} & \pair{\textbf{88.18}}{288} & \pair{\textbf{52.32}}{536} & \pair{48.87}{169} & \textbf{73.05} & 1,731 \\
\rowcolor{pbShade}
\hspace{1.5pt}\textbf{SMAT}\hspace{1.5pt}\minor{(within budget)} & \pair{\textbf{90.48}}{370} & \pair{80.80}{187} & \pair{\textbf{88.18}}{288} & \pair{48.67}{193} & \pair{48.87}{169} & 71.40 & 1,207 \\
\midrule
\multicolumn{8}{l}{\hspace{1.5pt}\textbf{SMAT vs.\ Union@16}\enspace\textcolor{pbGray}{\textbar}\enspace SMAT wins on \textcolor{pbUp}{\textbf{4 of 5 programs}} at three hours and within budget.}\\
\multicolumn{8}{@{}l@{}}{\renewcommand{\arraystretch}{.95}%
\begin{tabular}{P}
\comparison{At 3 hours} & \gain{6.48} & \gain{11.05} & \gain{0.49} & \gain{33.64} & \loss{1.62} & \gain{10.01} & \saving{130} \\
\comparison{Within budget} & \gain{6.48} & \gain{6.44} & \gain{0.49} & \gain{29.99} & \loss{1.62} & \gain{8.36} & \saving{654} \\
\end{tabular}}\\
\bottomrule
\end{tabular}
\end{table}

\textbf{Managing the team matters more than enlarging it.} Doubling the size of the Agensh team from 16 to 32 members raises the mean pass rate by only 3.49 percentage points at 60.8\% higher cost. Over the same three hours, SMAT averages 16.5 members yet outperforms the 32-member team on every task, with a mean pass rate 8.91 percentage points higher at 43.2\% lower total cost. Within budget, SMAT surpasses Union@16 on four tasks versus just one for Agensh (\(N=32\)).

\par

\begin{figure}[htbp]
\centering
\includegraphics[width=.96\linewidth]{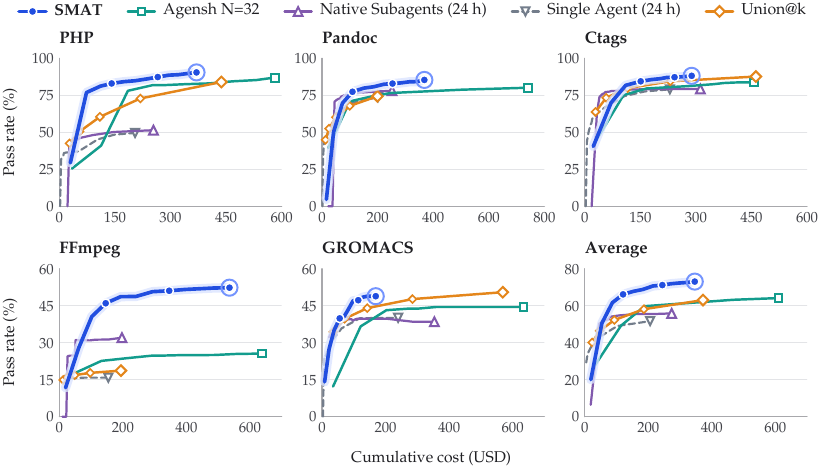}
\caption{\textbf{ProgramBench pass rate versus cost.}
Blue dots mark hours 1, 2 and 3, with the final point circled. 
Diamonds show Union@$k$ and total cost, both averaged over all $\binom{16}{k}$ subsets of runs ($k\in\{1,2,4,8,16\}$).
The last panel averages results across all five tasks.}
\label{fig:pb-cost}
\end{figure}

\Needspace{.4\textheight}
\subsection{Main Results on SWE-sweep}
\label{sec:swe-results}
\begin{table}[!htbp]
\centering
\caption{\textbf{SWE-sweep results.} We pool all 948 bugs to compute the overall Fix Rate and sum costs across the five repositories.}
\label{tab:swe-main}
\linespread{1.06}\fontsize{8.6}{10.2}\selectfont
\setlength{\tabcolsep}{0pt}
\renewcommand{\arraystretch}{1.10}
\setlength{\aboverulesep}{1.6pt}
\setlength{\belowrulesep}{1.6pt}
\begin{tabular}{w{l}{130pt}w{c}{24pt}w{c}{33pt}w{c}{26pt}w{c}{41pt}w{c}{27pt}w{c}{59pt}w{c}{56pt}}
\toprule
\multirow{2}{*}{\hspace{3pt}\textbf{Method}} & \multicolumn{5}{c}{\textbf{Fix Rate} (\%) $\uparrow$} & \multicolumn{2}{c}{\textbf{Overall}}\\
\cmidrule(l{2pt}r{3pt}){2-6}\cmidrule(l{3pt}r{2pt}){7-8}
& \textbf{V} & \textbf{pandas} & \textbf{Nim} & \textbf{Symfony} & \textbf{Rails} & \textbf{Fix Rate (\%)} & \textbf{Total Cost (\$)} \\
\midrule
\hspace{3pt}Union@20 & 5.44 & 6.58 & 4.17 & 2.68 & 7.86 & 5.38 & 154 \\
\hspace{3pt}Serial $\times$20 & 7.11 & 10.09 & \textbf{7.29} & 6.71 & \textbf{18.57} & 9.49 & 155 \\
\midrule
\hspace{3pt}Mini-swarm ($N=20$) & 8.79 & 10.53 & 5.21 & 8.72 & 12.86 & 9.07 & 181 \\
\hspace{3pt}Mini-swarm + compact ($N=20$) & 8.79 & 10.09 & 6.25 & 11.41 & 12.86 & 9.60 & 171 \\
\rowcolor{pbShade}
\hspace{3pt}\textbf{SMAT} & \textbf{10.04} & \textbf{14.47} & 6.25 & \textbf{13.42} & 15.00 & \textbf{11.60} & 232 \\
\bottomrule
\end{tabular}
\end{table}

\textbf{SMAT achieves the highest overall Fix Rate.} SMAT surpasses Union@20 on all five repositories and outperforms Serial~\ensuremath{\times 20} and both Mini-swarm variants overall (Table~\ref{tab:swe-main}). Its final Fix Rate is approximately 21\% higher than that of the strongest baseline, Mini-swarm + compact.

\textbf{SMAT's advantage persists at comparable cost.} As Figure~\ref{fig:swe-scaling} shows, SMAT achieves a higher Fix Rate than both Mini-swarm + compact and Serial~\ensuremath{\times 20} at comparable cost, while taking less time per repository than the latter (at most 2h vs.~12.1h on average)~\citep{swesweep_multiagent}. SMAT matches Mini-swarm + compact (N = 20) at 9.60\% with 13.4\% lower reported cost and 8.1\% fewer reported tokens.

\begin{figure}[!htbp]
\centering
\includegraphics[width=.90\linewidth]{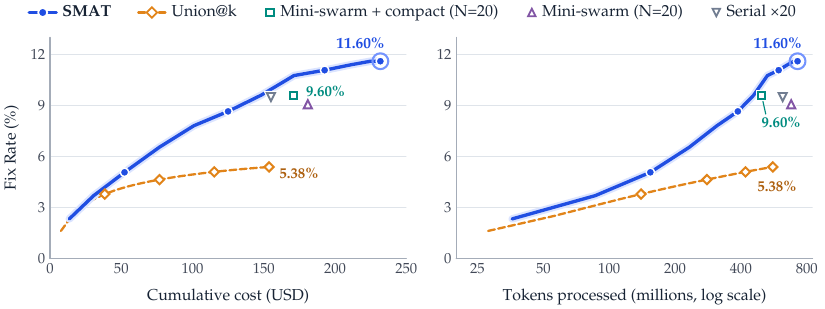}
\caption{\textbf{SWE-sweep fix rate versus cost and token usage.}
Blue dots mark SMAT at 30, 60, 90 and 120 minutes. For Union@$k$, we average fix rate, cost and
token usage over all $\binom{20}{k}$ subsets of independent runs ($k=1,\ldots,20$).
We show only the final results for Serial~$\times 20$ and both 20-agent
Mini-swarm variants~\citep{swesweep_multiagent}.}
\label{fig:swe-scaling}
\end{figure}

\subsection{Main Results on Terminal-Bench 4.1}
\label{sec:tb-results}
\ifdefined\table\else
  \documentclass{article}
  \usepackage[letterpaper,textwidth=5.5in,top=1in]{geometry}
  \usepackage[T1]{fontenc}
  \usepackage{graphicx,times,booktabs,array,multirow,xcolor,colortbl}
  \usepackage[font=small]{caption}
  \definecolor{pbShade}{HTML}{EFF0F2}
  \definecolor{pbGray}{gray}{0.39}
  \definecolor{pbGain}{HTML}{DCF0E2}
  \def\TBStandalone{1}
  \begin{document}
  \pagestyle{empty}
  \setcounter{table}{2}
\fi
\begin{table}[htbp]
\centering
\caption{\textbf{Terminal-Bench 4.1 results.} Means and sample SDs over three rounds. Tasks have equal weight.}
\label{tab:tb-main}
\linespread{1.06}\fontsize{8.6}{10.2}\selectfont
\setlength{\tabcolsep}{0pt}
\renewcommand{\arraystretch}{1.10}
\setlength{\aboverulesep}{1.6pt}
\setlength{\belowrulesep}{1.6pt}
\definecolor{tbUp}{HTML}{007A4D}
\newcommand{\tbRate}[2]{#1\,{\fontsize{6.4}{7}\selectfont\color{pbGray}±#2}}
\newcommand{\tbOurs}[2]{\cellcolor{pbShade}\tbRate{\textbf{#1}}{#2}}
\newcommand{\tbLead}[2][\uparrow]{\cellcolor{pbGain}\textcolor{tbUp}{\scalebox{.95}{\fontsize{8}{9}\selectfont\sffamily\bfseries\boldmath$#1$\,#2}}}
\begin{tabular}{w{l}{62pt}*{3}{w{c}{42pt}}*{3}{w{c}{46pt}}*{2}{w{c}{32pt}}}
\toprule
\multirow{2}{*}{\hspace{3pt}\textbf{Metric}} &
\multicolumn{3}{c}{\textbf{Independent parallel agents}} &
\multicolumn{2}{c}{\textbf{Other decentralized teams}} &
\multirow{2}{*}{\textbf{SMAT}} &
\multicolumn{2}{c}{\textbf{SMAT gain over}} \\
\cmidrule(l{2pt}r{3pt}){2-4}\cmidrule(l{2pt}r{2pt}){5-6}\cmidrule(l{2pt}r{2pt}){8-9}
& Mean@$k$ & Vote@$k$ & pass@$k$ & DeLM & Agensh & & Vote@$k$ & pass@$k$ \\
\midrule
\hspace{3pt}Avg.~Acc.\ (\%) $\uparrow$ & \tbRate{57.64}{1.41} & \tbRate{60.12}{2.73} & \tbRate{65.48}{1.03} & \tbRate{52.38}{1.03} & \tbRate{58.93}{4.72} & \tbOurs{68.45}{1.03} & \tbLead{8.33} & \tbLead{2.98} \\
\hspace{3pt}Avg. cost (\$) $\downarrow$ & \multicolumn{3}{c}{\tbRate{106.12}{4.41}} & \tbRate{99.44}{7.08} & \tbRate{138.08}{7.19} & \tbOurs{92.74}{2.04} & \multicolumn{2}{c}{\tbLead[\downarrow]{12.6\%}} \\
\bottomrule
\end{tabular}
\end{table}
\ifdefined\TBStandalone\end{document}\fi

\textbf{SMAT can achieve collective intelligence even on largely sequential tasks.}
SMAT leads Mean@\(k\) by 10.81 percentage points and Vote@\(k\) by 8.33. Even against pass@\(k\), which credits a task if any of the \(k\) attempts succeeds, SMAT leads by 2.98 percentage points at 12.6\% lower cost (Table~\ref{tab:tb-main}).

\textbf{Neither fixed-size team reaches pass@\(k\).}
Agensh and DeLM use two agents on every task, whereas SMAT lets members adapt their team structure and jointly manage shared context as tasks evolve. SMAT leads Agensh, the stronger of the two, by 9.52 percentage points at 32.8\% lower cost.

\par\endgroup

\par\endgroup

\clearpage
\section{Self-Management in Practice}\label{sec:analysis}
\begingroup\linespread{.95}\selectfont
\setlength{\intextsep}{3pt plus 1pt minus 1pt}
\setlength{\parskip}{2.5pt plus 1pt minus 1pt}
\captionsetup[table]{skip=4pt}
\subsection{Ablation Study}
\label{sec:ablation}
\begin{table}[!htbp]
\centering
\caption{\textbf{Ablation of self-managing team structure and context.} Each cell reports the pass rate (\%) and cost in gray. $\Delta$ compares adjacent rows.}
\label{tab:ablation}
\linespread{1.06}\fontsize{8.3}{10.0}\selectfont
\setlength{\tabcolsep}{0pt}
\renewcommand{\arraystretch}{1.10}
\setlength{\aboverulesep}{1.6pt}
\setlength{\belowrulesep}{1.6pt}
\newcommand{\abPair}[2]{#1\hspace{1.0pt}{\fontsize{6.2}{7}\selectfont\textcolor{pbGray}{(\$#2)}}}
\newcommand{\abUp}[1]{\cellcolor{pbGain}\textcolor{pbGreen}{\scalebox{.95}{\fontsize{7.8}{9}\selectfont\sffamily\bfseries\boldmath$\uparrow$\,#1}}}
\begin{tabular}{w{l}{96pt}w{c}{37pt}w{c}{34.6pt}*{5}{w{c}{46pt}}}
\toprule
\multirow{2}{*}{\hspace{2pt}\textbf{Method}}
 & \multicolumn{2}{c}{\textbf{Self-Management}}
 & \multicolumn{2}{c}{\textbf{Pandoc}}
 & \multicolumn{3}{c}{\textbf{FFmpeg}} \\
\cmidrule(l{1pt}r{1pt}){2-3}\cmidrule(l{3pt}r{3pt}){4-5}\cmidrule(l{3pt}r{3pt}){6-8}
 & Structure & Context & \$187--246 & \$315--504 & \$102--132 & \$242--290 & \$346--428 \\
\midrule
\hspace{2pt}Agensh $N{=}32$ & -- & --
 & \abPair{76.54}{246} & \abPair{78.81}{504} & \abPair{22.62}{132} & \abPair{24.73}{290} & \abPair{24.96}{428} \\
\hspace{2pt}SMAT w/o Context Mgmt. & $\checkmark$ & --
 & \abPair{78.50}{215} & \abPair{81.32}{316} & \abPair{37.59}{118} & \abPair{45.45}{257} & \abPair{47.35}{388} \\
\rowcolor{pbShade}
\hspace{2pt}\textbf{SMAT} (full) & $\checkmark$ & $\checkmark$
 & \abPair{\textbf{80.80}}{187} & \abPair{\textbf{84.14}}{315} & \abPair{\textbf{40.61}}{102} & \abPair{\textbf{48.77}}{242} & \abPair{\textbf{51.07}}{346} \\
\midrule
\multicolumn{3}{c}{$\Delta$ from self-managed structure}
 & \abUp{1.96} & \abUp{2.51} & \abUp{14.97} & \abUp{20.72} & \abUp{22.39} \\
\multicolumn{3}{c}{$\Delta$ from self-managed context}
 & \abUp{2.30} & \abUp{2.82} & \abUp{3.02} & \abUp{3.32} & \abUp{3.72} \\
\bottomrule
\end{tabular}
\end{table}

\textbf{Self-managing team structure sustains progress where fixed teams plateau.}
On FFmpeg, the fixed 32-agent Agensh team gains just 2.34 percentage points from \$132 to \$428 (Table~\ref{tab:ablation}).
From \$118 to \$388, SMAT w/o Context Mgmt.\ climbs 9.76 points, pulling 22.39 points ahead.
On Pandoc, where the fixed 32-agent team already reaches 78.81\%, managing team structure still improves pass rates at lower cost in both budget tiers.

\textbf{Self-managing team context consistently improves performance further.}
Full SMAT outperforms SMAT w/o Context Mgmt.\ at comparable cost across all five comparisons.

\subsection{How does SMAT manage team structure?}
\label{sec:pb-organization}
\textbf{Teams adapt their size to the changing demands of each task.}
As Figure~\ref{fig:pb-organization} shows, peak team size ranges from 9 to 31 members, and evolves differently over time.
On Ctags, the team grows quickly to 19 within 20 minutes, then declines steadily after minute 60 to 5 as components finish.
On FFmpeg, the team reaches 27 members within 20 minutes and keeps expanding mid-run to 31---for example, recruiting a teammate for audio encoding at minute 106---before shrinking near the end.
Appendix~\ref{app:team-size} shows similar adaptation on SWE-sweep and Terminal-Bench.

\looseness=-1\relax
\textbf{Organizational responsibility spreads from initial members to new recruits.}
Both the FFmpeg and Pandoc teams grow rapidly in the first 30 minutes. As new work emerges, members recruit others and retire when their subtasks are complete. On Pandoc, between minutes 30 and 60, one member asks for help and recruits a teammate, who offers to take on one part of the work and in turn recruits another to handle the rest. 
Each new member adds to the team's capacity both to do the work and to organize it.

\par\endgroup
\begingroup
\setlength{\intextsep}{3pt plus 1pt minus 1pt}
\captionsetup[figure]{skip=4pt}
\begin{figure}[!htbp]
\centering
\includegraphics[width=.75\linewidth]{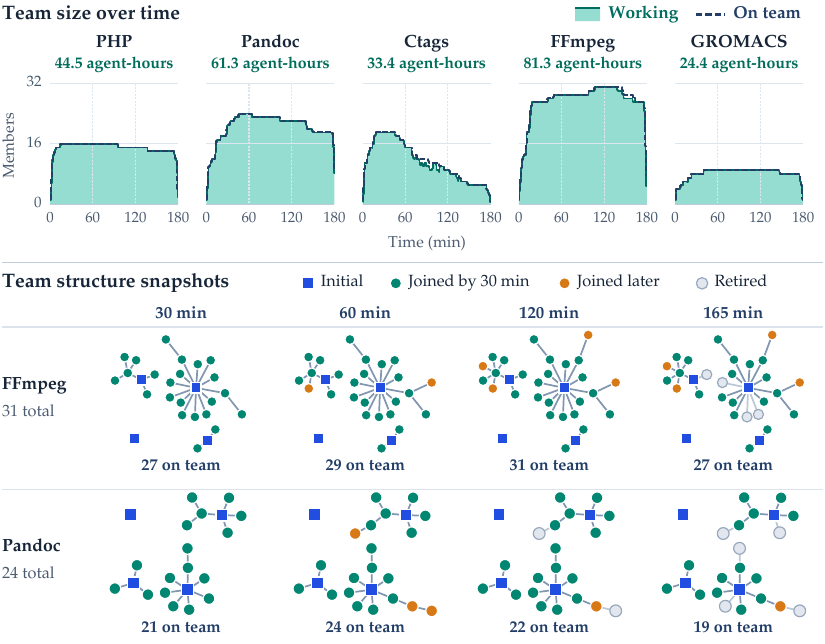}
\caption{\textbf{Teams adapt their size and structure across tasks and as the work unfolds.} New members join with equal authority, adding to the team's capacity to organize itself.}
\label{fig:pb-organization}
\end{figure}

\endgroup

\subsection{How does SMAT manage team context?}
\label{sec:pb-context}
\begin{figure}[!htbp]
\centering
\includegraphics[width=\linewidth]{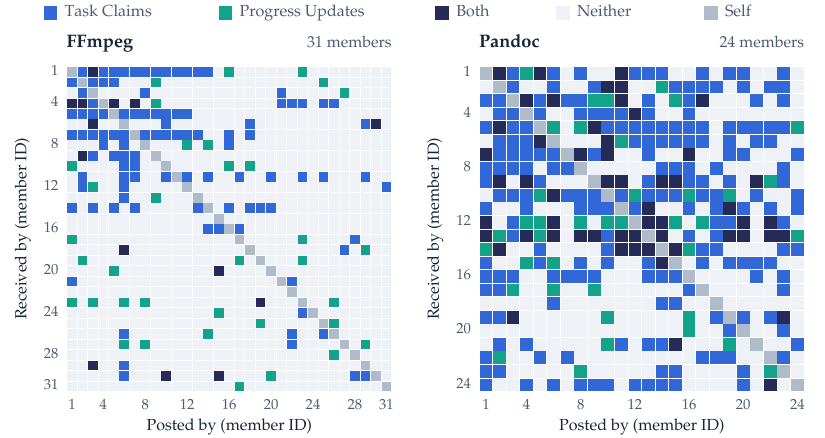}
\caption{\textbf{Shared context propagates rapidly across peers.} Columns show who posted a note and rows show who retrieved it within five minutes.}
\label{fig:pb-context}
\end{figure}

\textbf{Nearly every member contributes to and draws on shared knowledge.}
A member's decisions and progress quickly become shared knowledge: across FFmpeg and Pandoc, teammates retrieved 207 task claims and 132 progress updates within five minutes of posting, flowing in both directions between initial members and later recruits (Figure~\ref{fig:pb-context}). Task claims spread more broadly than other updates, as peers check open claims across the team to avoid duplicate work.

\textbf{Keeping shared context current helps teams stay aligned.}
SMAT members can revise a claim in place when its scope changes or withdraw it when they move on, whereas Agensh leaves the original claim searchable, potentially misleading members about task assignments. Although SMAT members changed only 2.0--6.7\% of shared notes per program---concentrating updates on task claims---they never retrieved an outdated claim, compared with 484 such retrievals in Agensh across all five tasks (Table~\ref{tab:claim-updates}). Up-to-date shared knowledge may help members avoid conflicting changes. SMAT shows lower PR conflict rates and shorter mean fix times on four of the five tasks.

\begin{table}[!htbp]
\centering
\caption{\textbf{SMAT keeps shared knowledge current, with generally lower PR conflict rates.} We report the share of notes changed after posting, overall and for task claims alone. We count each retrieval of a withdrawn or superseded claim. The conflict rate is the share of submitted PRs that encounter an outdated branch head, a competing push, or a content conflict. Fix time runs from the first conflict to a successful merge.}
\label{tab:claim-updates}
\linespread{1.06}\fontsize{8.6}{10.2}\selectfont
\setlength{\tabcolsep}{0pt}
\renewcommand{\arraystretch}{1.10}
\setlength{\aboverulesep}{1.6pt}
\setlength{\belowrulesep}{1.6pt}
\newcommand{\compareValues}[2]{%
  \makebox[24pt][r]{\textcolor{pbGray}{#1}}%
  \makebox[12pt]{\textcolor{pbGray}{$\rightarrow$}}%
  \makebox[24pt][l]{#2}}
\begin{tabular}{w{l}{96pt}*{5}{w{c}{60pt}}}
\toprule
\textbf{Metric} & \textbf{PHP} & \textbf{Pandoc} & \textbf{Ctags}
 & \textbf{FFmpeg} & \textbf{GROMACS} \\
\midrule
\multicolumn{6}{l}{\textit{SMAT --- share of entries changed after posting}} \\
All shared notes & 4.9\% & 6.4\% & 3.6\% & 6.7\% & 2.0\% \\
Task claims & 7.9\% & 9.5\% & 5.0\% & 4.9\% & 0.8\% \\
\midrule
\multicolumn{6}{l}{\textit{Agensh ($N{=}32$) $\rightarrow$ SMAT}} \\
Outdated claim retrievals\,$\downarrow$
 & \compareValues{99}{\textbf{0}}
 & \compareValues{39}{\textbf{0}}
 & \compareValues{232}{\textbf{0}}
 & \compareValues{17}{\textbf{0}}
 & \compareValues{97}{\textbf{0}} \\
PR conflict rate\,$\downarrow$
 & \compareValues{8.7\%}{\textbf{3.6\%}}
 & \compareValues{7.5\%}{\textbf{5.5\%}}
 & \compareValues{6.7\%}{\textbf{4.3\%}}
 & \compareValues{15.3\%}{\textbf{10.9\%}}
 & \compareValues{6.4\%}{7.9\%} \\
Mean fix time\,$\downarrow$
 & \compareValues{22.3\,s}{\textbf{17.2\,s}}
 & \compareValues{31.3\,s}{\textbf{16.5\,s}}
 & \compareValues{21.2\,s}{\textbf{12.7\,s}}
 & \compareValues{21.3\,s}{\textbf{15.2\,s}}
 & \compareValues{27.7\,s}{33.2\,s} \\
\bottomrule
\end{tabular}
\end{table}

\clearpage
\begingroup
\linespread{0.97}\selectfont
\setlength{\parskip}{3pt plus 1pt minus 1pt}
\setlength{\intextsep}{5pt plus 1pt minus 1pt}
\setlength{\textfloatsep}{6pt plus 1pt minus 1pt}
\captionsetup{skip=4pt}
\section{How Does Self-Management Unlock Collective Intelligence?}
\label{sec:cases}
\begingroup
\setlength{\intextsep}{10pt plus 1pt minus 1pt}
\setlength{\parskip}{7pt plus 1pt minus 1pt}
\subsection{SMAT reorganizes the team as the work unfolds}
\label{sec:sol-case}
We examined the execution traces of three teams rebuilding FFmpeg to understand how they responded to a common challenge. Producing a video with sound under the default settings required both an MPEG-4 video encoder and an AAC audio encoder. As Figure~\ref{fig:sol-codecs} shows, all three teams identified missing encoders, but only SMAT implemented both.

\begin{figure}[!htbp]
\centering
\includegraphics[width=\linewidth]{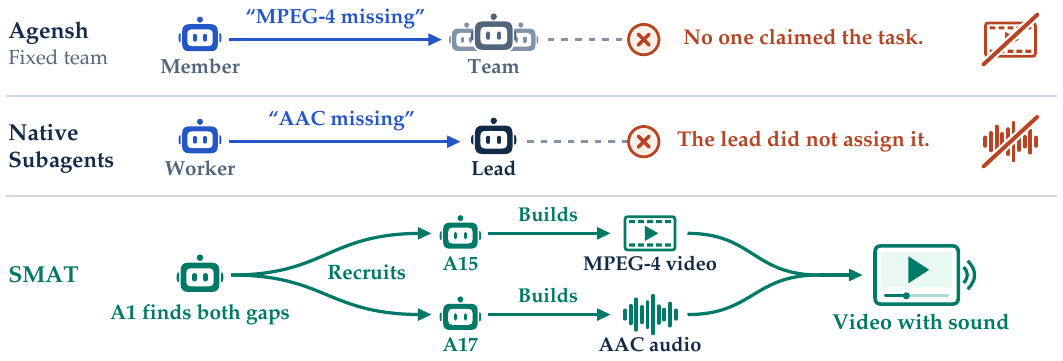}
\caption{\textbf{Only SMAT recruited help in time to solve the problem.}
In Agensh, no one claimed the task even though a member reported that MPEG-4 video was missing.
In Native Subagents, the lead never assigned the task even after a worker reported that AAC audio was missing.
In SMAT, the member who spotted both gaps promptly recruited two teammates to fill them in parallel.}
\label{fig:sol-codecs}
\end{figure}

Spotting a missing dependency is only half the challenge. Fixed-size teams cannot expand when everyone is focused on their own tasks, while Native Subagents separates who discovers new work from who can delegate it, so a busy lead can overlook reported gaps. \textbf{In SMAT, members who spot a gap can immediately recruit teammates to fill it.} This also explains how SMAT surpasses Union@$k$: without collaboration, separate attempts cannot build on one another's progress.

\par\endgroup

\subsection{SMAT reshapes the work to fit the team}
\label{sec:astra}
\textbf{A self-managing team can change the structure of the work to suit the way it collaborates.}
One developer can add audio formats to \texttt{media.py} one at a time, whereas for a team, everyone editing the same file turns it into a bottleneck. In a separate FFmpeg run with GPT-6.2 Astra, as the team grew, A3 proposed a plugin convention to avoid file collisions and built the shared plugin interface in Figure~\ref{fig:astra}. Current peers adopted it right away, and 13 members who joined later drew on shared context to add 19 audio plugins.

SMAT gives every member agency to manage the team. With a growing, self-managing team in mind, A3 proactively turned a bottleneck into an opportunity for current and future teammates to contribute independently. \textbf{The work shapes the team, and a self-managing team can in turn reshape the work.}

\begin{figure}[!htbp]
\centering
\includegraphics[width=\linewidth]{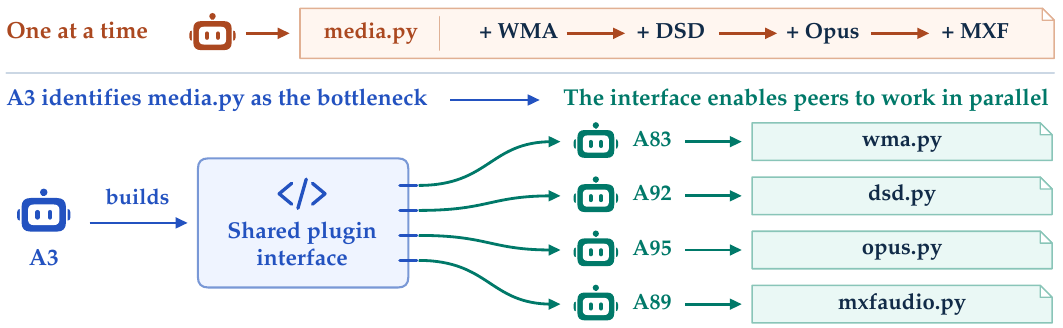}
\caption{\textbf{A3 looked beyond its own task and opened the way for the team to collaborate at scale.} 
Anticipating that concurrent edits to \texttt{media.py} could collide as the team grew, A3 built a shared plugin interface so teammates, including those yet to join (A83, A92, A95, and A89 shown here), could add audio formats in parallel.}
\label{fig:astra}
\end{figure}

\Needspace{10\baselineskip}

\setlength{\intextsep}{3pt plus 1pt minus 1pt}
\subsection{SMAT scales the capacity to organize as the team grows}
\label{sec:smt-case}
To test whether agent collective intelligence can surpass in hours what groups of human experts develop over years, we used SMAT with GPT-6.3 Astra to build an SMT solver from scratch. In our local evaluation, SMAT's solver outscored the human teams' winning solvers on all five tracks of SMT-COMP 2026. Appendix~\ref{app:smt-evaluation} details the setup and results.

At this scale, organizing the work outgrows any single mind, whether a human designer or a central orchestrator. In SMAT, every member holds equal authority to manage the team, so organizing spreads across peers alongside the work itself.

\begin{figure}[!ht]
\centering
\includegraphics[width=0.88\linewidth]{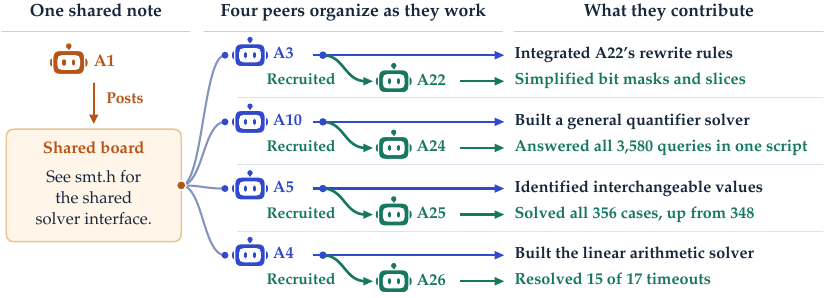}
\caption{\textbf{SMAT members organized the team in parallel as they built the solver.}
After A1 shared the solver interface on the shared board, four members
each recruited a teammate within the same eight-second window.
All eight contributed code that was merged into the solver.}
\label{fig:smt-branches}
\end{figure}

With peers recruiting and organizing in parallel (Figure~\ref{fig:smt-branches}), a team starting from a single agent reached 147 active members in under 19~minutes. Across the run, 50 of the 150 members recruited others, and every member contributed to the solver. \textbf{Because every member is also an organizer, growing the team scales its capacity to organize alongside the work.}

\par\endgroup

\begingroup
\linespread{0.97}\selectfont
\makeatletter
\renewcommand{\paragraph}{\@startsection{paragraph}{4}{\z@}{3pt plus 1pt minus 1pt}{-1em}{\normalsize\bfseries}}
\makeatother
\frenchspacing
\setlength{\parskip}{1pt plus 1pt minus 1pt}
\section{Related Work}\label{sec6:related-works}
\paragraph{LLM-Based Multi-Agent Systems.}
Multi-agent systems differ in how they organize the team.
Some systems define roles and workflows in advance~\citep{hong2023metagpt,qian2024chatdev} or optimize how agents communicate~\citep{zhuge2024gptswarm}.
Others rely on an orchestrator to assign work as the task unfolds~\citep{fourney2024magenticone,chi2025organization,kimi2026k25}.
In DeLM and Agensh, peers coordinate the work among themselves, but within a preset team~\citep{mao2026delm,zhan2026agensh}.
SMAT gives peers the authority to reshape team structure and to manage shared context.
Every recruit shares this authority, so members working on different parts of the task can organize the team in parallel.

\paragraph{Shifting Control from the Harness to the Model.}
As models grow more capable, presets fixed in the harness can limit how they adapt to the task~\citep{zeng2026freehand}.
Prior work gives individual models control over how they act~\citep{yao2023react,schick2023toolformer,wang2024codeact} and what they remember in their own context~\citep{packer2023memgpt,shao2026context}.
In SMAT, models collectively manage the
team’s size and structure as the work unfolds.
Models also curate what stays on the shared board, while retrieving relevant updates into their private contexts.

\paragraph{Collective Intelligence in Agent Teams.}
Collective intelligence requires outperforming independent agents at the same cost~\citep{he2026recursive}.
How much collaboration helps depends on the task and how the team is organized~\citep{kim2025scaling,wang2026parallelteams,pappu2026selforganizing}.
\citet{he2026recursive} show that sharing facts distributed across agents can help a team surpass pass@$k$ at the same token budget.
We ask whether SMAT can surpass pass@$k$ and even Union@$k$ at no greater cost, and trace how self-management unlocks it.

\section{Limitations and Future Directions}\label{sec7:limitations-future}
\paragraph{Measuring Collective Intelligence.}
Most agent benchmarks today are designed to measure individual intelligence.
Yet many of the greatest achievements of human collective intelligence,
from scientific discoveries to large-scale engineering projects, would be
difficult to conceive as tasks for a single individual.
We need benchmarks designed specifically for collective intelligence,
with more open-ended problems that require agents to discover how to divide
the work, develop complementary expertise, and build on one another's
progress over time.

\paragraph{Learning to Organize.}
SMAT gives every member the authority to organize the team.
How well members exercise that authority depends on what the underlying
model has already learned.
When should a member recruit help, and when should it finish the work itself?
A recruit's contribution may benefit many teammates, including those yet to join.
Learning to organize requires models to judge their decisions by what the
whole team eventually achieves.

\par\endgroup

\begingroup
\small\linespread{.86}\selectfont
\setlength{\bibsep}{0pt plus .1pt}
\urlstyle{same}
\frenchspacing
\spaceskip=.22em plus .1em minus .065em
\raggedbottom
\bibliographystyle{unsrtnat}
\bibliography{bibliography}

\begin{thebibliography}{35}
\providecommand{\natexlab}[1]{#1}
\providecommand{\url}[1]{\texttt{#1}}
\expandafter\ifx\csname urlstyle\endcsname\relax
  \providecommand{\doi}[1]{doi: #1}\else
  \providecommand{\doi}{doi: \begingroup \urlstyle{rm}\Url}\fi

\bibitem[{Anthropic}(2026)]{anthropic2026fermat}
{Anthropic}.
\newblock {Formalizing Fermat's Last Theorem}, September 4 2026.
\newblock URL \url{https://www.anthropic.com/research/formalizing-fermats-last-theorem}.

\bibitem[{OpenAI}(2026)]{openai2026navierstokes}
{OpenAI}.
\newblock {On the Navier--Stokes Millennium Prize Problem}, September 8 2026.
\newblock URL \url{https://openai.com/index/navier-stokes-solution/}.

\bibitem[He et~al.(2026)He, Cai, Wu, Zheng, Jiang, Li, Ma, Fei-Fei, Guibas, Wetzstein, Choi, and Hong]{he2026recursive}
Lixuan He, Shengqu Cai, Fang Wu, Shikang Zheng, Liwei Jiang, Manling Li, Yi~Ma, Li~Fei-Fei, Leonidas Guibas, Gordon Wetzstein, Yejin Choi, and Yining Hong.
\newblock {Recursive Collective Intelligence: Emergence on an Equal-Budget Ladder in Multi-Agent LLM Systems}.
\newblock arXiv:2611.32606, 2026.
\newblock URL \url{https://arxiv.org/abs/2611.32606}.

\bibitem[Tran and Kiela(2026)]{tran2026singleagent}
Dat Tran and Douwe Kiela.
\newblock {Single-Agent LLMs Outperform Multi-Agent Systems on Multi-Hop Reasoning Under Equal Thinking Token Budgets}.
\newblock arXiv:2604.02460, 2026.
\newblock URL \url{https://arxiv.org/abs/2604.02460}.

\bibitem[Choi et~al.(2025)Choi, Zhu, and Li]{choi2025debate}
Hyeong~Kyu Choi, Jerry Zhu, and Sharon Li.
\newblock {Debate or Vote: Which Yields Better Decisions in Multi-Agent Large Language Models?}
\newblock In D.~Belgrave, C.~Zhang, H.~Lin, R.~Pascanu, P.~Koniusz, M.~Ghassemi, and N.~Chen, editors, \emph{Advances in Neural Information Processing Systems}, volume 38, Main Conference, pages 101732--101764. Curran Associates, Inc., 2025.
\newblock \doi{10.52202/085713-3405}.
\newblock URL \url{https://proceedings.neurips.cc/paper_files/paper/2025/file/934252acd87f254d5d4672fbde283bd2-Paper-Conference.pdf}.

\bibitem[Pappu et~al.(2026)Pappu, Suzgun, Kwon, Bianchi, El, Kochenderfer, Cao, and Zou]{pappu2026selforganizing}
Aneesh Pappu, Mirac Suzgun, Yongchan Kwon, Federico Bianchi, Batu El, Mykel~J. Kochenderfer, Hancheng Cao, and James Zou.
\newblock {Self-Organizing Agent Teams Learn to Reason Together}.
\newblock arXiv:2609.22682, 2026.
\newblock URL \url{https://arxiv.org/abs/2609.22682}.

\bibitem[Hong et~al.(2023)Hong, Zheng, Chen, Cheng, Zhang, Wang, Yau, Lin, Zhou, Ran, Xiao, and Wu]{hong2023metagpt}
Sirui Hong, Xiawu Zheng, Jonathan Chen, Yuheng Cheng, Ceyao Zhang, Zili Wang, Steven Ka~Shing Yau, Zijuan Lin, Liyang Zhou, Chenyu Ran, Lingfeng Xiao, and Chenglin Wu.
\newblock {MetaGPT: Meta Programming for Multi-Agent Collaborative Framework}.
\newblock arXiv:2308.00352v1, 2023.
\newblock URL \url{https://arxiv.org/abs/2308.00352v1}.

\bibitem[Qian et~al.(2024)Qian, Liu, Liu, Chen, Dang, Li, Yang, Chen, Su, Cong, Xu, Li, Liu, and Sun]{qian2024chatdev}
Chen Qian, Wei Liu, Hongzhang Liu, Nuo Chen, Yufan Dang, Jiahao Li, Cheng Yang, Weize Chen, Yusheng Su, Xin Cong, Juyuan Xu, Dahai Li, Zhiyuan Liu, and Maosong Sun.
\newblock {C}hat{D}ev: Communicative agents for software development.
\newblock In Lun-Wei Ku, Andre Martins, and Vivek Srikumar, editors, \emph{Proceedings of the 62nd Annual Meeting of the {A}ssociation for {C}omputational {L}inguistics (Volume 1: Long Papers)}, pages 15174--15186, Bangkok, Thailand, August 2024. Association for Computational Linguistics.
\newblock \doi{10.18653/v1/2024.acl-long.810}.
\newblock URL \url{https://aclanthology.org/2024.acl-long.810/}.

\bibitem[Mao et~al.(2026)Mao, Gu, Chauhan, Zhang, Kang, and Mirhoseini]{mao2026delm}
Yuzhen Mao, Jerry Gu, Aadi Chauhan, Qizheng Zhang, Hangoo Kang, and Azalia Mirhoseini.
\newblock {Decentralized Multi-Agent Systems with Shared Context}.
\newblock arXiv:2606.10662, 2026.
\newblock URL \url{https://arxiv.org/abs/2606.10662}.

\bibitem[Zhan et~al.(2026)Zhan, Song, Dong, Huang, Lian, Xia, and Wei]{zhan2026agensh}
Zhihao Zhan, Ting Song, Li~Dong, Shaohan Huang, Jianxun Lian, Yan Xia, and Furu Wei.
\newblock {Agensh: Scaling Organizational Intelligence to 1,024 Agents}.
\newblock \emph{arXiv preprint arXiv:2609.26781}, 2026.
\newblock URL \url{https://arxiv.org/abs/2609.26781}.

\bibitem[Wang et~al.(2026)Wang, Chen, Li, Chalamala, and Liu]{wang2026parallelteams}
Junlin Wang, Haozhe Chen, Ang Li, Rahul Chalamala, and Zhuang Liu.
\newblock {Test-Time Compute Scales Better with Parallel Agent Teams}.
\newblock arXiv:2611.09798, 2026.
\newblock URL \url{https://arxiv.org/abs/2611.09798}.

\bibitem[Zhuge et~al.(2024)Zhuge, Wang, Kirsch, Faccio, Khizbullin, and Schmidhuber]{zhuge2024gptswarm}
Mingchen Zhuge, Wenyi Wang, Louis Kirsch, Francesco Faccio, Dmitrii Khizbullin, and J\"{u}rgen Schmidhuber.
\newblock {GPTS}warm: Language agents as optimizable graphs.
\newblock In Ruslan Salakhutdinov, Zico Kolter, Katherine Heller, Adrian Weller, Nuria Oliver, Jonathan Scarlett, and Felix Berkenkamp, editors, \emph{Proceedings of the 41st International Conference on Machine Learning}, volume 235 of \emph{Proceedings of Machine Learning Research}, pages 62743--62767. PMLR, 21--27 Jul 2024.
\newblock URL \url{https://proceedings.mlr.press/v235/zhuge24a.html}.

\bibitem[Fourney et~al.(2024)Fourney, Bansal, Mozannar, Tan, Salinas, Zhu, Niedtner, Proebsting, Bassman, Gerrits, Alber, Chang, Loynd, West, Dibia, Awadallah, Kamar, Hosn, and Amershi]{fourney2024magenticone}
Adam Fourney, Gagan Bansal, Hussein Mozannar, Cheng Tan, Eduardo Salinas, Erkang~(Eric) Zhu, Friederike Niedtner, Grace Proebsting, Griffin Bassman, Jack Gerrits, Jacob Alber, Peter Chang, Ricky Loynd, Robert West, Victor Dibia, Ahmed Awadallah, Ece Kamar, Rafah Hosn, and Saleema Amershi.
\newblock {Magentic-One: A Generalist Multi-Agent System for Solving Complex Tasks}.
\newblock arXiv:2411.04468, 2024.
\newblock URL \url{https://arxiv.org/abs/2411.04468}.

\bibitem[Chi et~al.(2025)Chi, Dong, Dong, Hao, Wu, Huang, and Wei]{chi2025organization}
Zewen Chi, Li~Dong, Qingxiu Dong, Yaru Hao, Xun Wu, Shaohan Huang, and Furu Wei.
\newblock {The Era of Agentic Organization: Learning to Organize with Language Models}.
\newblock arXiv:2510.26658, 2025.
\newblock URL \url{https://arxiv.org/abs/2510.26658}.

\bibitem[{Kimi Team}(2026)]{kimi2026k25}
{Kimi Team}.
\newblock {Kimi K2.5: Visual Agentic Intelligence}.
\newblock arXiv:2602.02276, 2026.
\newblock URL \url{https://arxiv.org/abs/2602.02276}.

\bibitem[Yang et~al.(2026)Yang, Lieret, Ma, Thakkar, Pedchenko, Sootla, McMilin, Yin, Hou, Synnaeve, Yang, and Press]{yang2026programbenchlanguagemodelsrebuild}
John Yang, Kilian Lieret, Jeffrey Ma, Parth Thakkar, Dmitrii Pedchenko, Sten Sootla, Emily McMilin, Pengcheng Yin, Rui Hou, Gabriel Synnaeve, Diyi Yang, and Ofir Press.
\newblock {ProgramBench: Can Language Models Rebuild Programs From Scratch?}
\newblock arXiv:2605.03546, 2026.
\newblock URL \url{https://arxiv.org/abs/2605.03546}.

\bibitem[Lieret et~al.(2026)Lieret, Ma, Kindi, Wei, Ma, Sootla, Thakkar, Zhou, Yin, Hou, Press, and Yang]{lieret2026swesweep}
Kilian Lieret, Jeffrey~Jian Ma, Rahul Kindi, Yuxiang Wei, Jeremy Ma, Sten Sootla, Parth Thakkar, Chao~Beyond Zhou, Pengcheng Yin, Rui Hou, Ofir Press, and John Yang.
\newblock {SWE-sweep: Can Agents Autonomously Find and Fix Bugs?}
\newblock arXiv:2611.35250, 2026.
\newblock URL \url{https://arxiv.org/abs/2611.35250}.

\bibitem[Ma et~al.(2026)Ma, Lieret, Yang, and Press]{swesweep_multiagent}
Jeremy Ma, Kilian Lieret, John Yang, and Ofir Press.
\newblock Do multi-agent systems get higher scores on {SWE-sweep}?, 2026.
\newblock URL \url{https://swesweep.com/multi-agent/}.

\bibitem[Merrill et~al.(2026)Merrill, Shaw, Carlini, Li, Raj, Bercovich, Shi, Shin, Walshe, Buchanan, Shen, Ye, Lin, Poulos, Wang, Nezhurina, Jitsev, Lu, Mastromichalakis, Xu, Chen, Liu, Zhang, Chen, Kashyap, Uslu, Li, Wu, Yan, Bian, Sharma, Sun, Dillmann, Anand, Lanpouthakoun, Koopah, Hu, Guha, Dreiman, Zhu, Krauth, Zhong, Muennighoff, Amanfu, Tan, Pimpalgaonkar, Aggarwal, Lin, Lan, Zhao, Liang, Wang, Wang, Zhou, Heineman, Liu, Trivedi, Yang, Lin, Shetty, Yang, Omi, Raoof, Li, Zhuo, Lin, Dai, Wang, Chai, Zhou, Wahdany, She, Hu, Dong, Zhu, Cui, Saiyed, Kolbeinsson, Hu, Rytting, Marten, Wang, Dimakis, Konwinski, and Schmidt]{merrill2026terminalbench}
Mike~A. Merrill, Alexander~G. Shaw, Nicholas Carlini, Boxuan Li, Harsh Raj, Ivan Bercovich, Lin Shi, Jeong~Yeon Shin, Thomas Walshe, E.~Kelly Buchanan, Junhong Shen, Guanghao Ye, Haowei Lin, Jason Poulos, Maoyu Wang, Marianna Nezhurina, Jenia Jitsev, Di~Lu, Orfeas~Menis Mastromichalakis, Zhiwei Xu, Zizhao Chen, Yue Liu, Robert Zhang, Leon~Liangyu Chen, Anurag Kashyap, Jan-Lucas Uslu, Jeffrey Li, Jianbo Wu, Minghao Yan, Song Bian, Vedang Sharma, Ke~Sun, Steven Dillmann, Akshay Anand, Andrew Lanpouthakoun, Bardia Koopah, Changran Hu, Etash Guha, Gabriel H.~S. Dreiman, Jiacheng Zhu, Karl Krauth, Li~Zhong, Niklas Muennighoff, Robert Amanfu, Shangyin Tan, Shreyas Pimpalgaonkar, Tushar Aggarwal, Xiangning Lin, Xin Lan, Xuandong Zhao, Yiqing Liang, Yuanli Wang, Zilong Wang, Changzhi Zhou, David Heineman, Hange Liu, Harsh Trivedi, John Yang, Junhong Lin, Manish Shetty, Michael Yang, Nabil Omi, Negin Raoof, Shanda Li, Terry~Yue Zhuo, Wuwei Lin, Yiwei Dai, Yuxin Wang, Wenhao Chai, Shang Zhou, Dariush Wahdany, Ziyu She,
  Jiaming Hu, Zhikang Dong, Yuxuan Zhu, Sasha Cui, Ahson Saiyed, Arinbj{\"o}rn Kolbeinsson, Jesse Hu, Christopher~Michael Rytting, Ryan Marten, Yixin Wang, Alex Dimakis, Andy Konwinski, and Ludwig Schmidt.
\newblock {Terminal-Bench: Benchmarking Agents on Hard, Realistic Tasks in Command Line Interfaces}.
\newblock arXiv:2601.11868, 2026.
\newblock URL \url{https://arxiv.org/abs/2601.11868}.

\bibitem[Marten et~al.(2026)Marten, Shaw, Bercovich, Droste, Cerruti, Dillmann, Wang, Wahdany, Hart, Krauth, {ScaleAI}, {Snorkel AI}, {Turing}, {gNucleus AI}, {Boolean AI}, Carlini, Lyu, Wei, Khatua, Pl{\"u}ster, Dwivedi, Sutcliffe, {Yuming}, Tivris, Wang, Goh, Xing, Lin, Salia, Seol, Bao, Ouyang, Park, Walsh, Kong, Ivanov, Ubl, Liamets, Menis, Migdal, Bao, Movva, Ben~Chaim, Srinath, Bogdanik, Yadav, Benjamin, Kung, Hughes, Lan, Gupta, Mishra, Wang, He, Tu, Montgomery, Tu, Naik, Mortensen, Zhang, Mathur, Liu, Singh, Yu, Feng, Gangal, Tao, Ruan, Mueller, Cabezas, Bauer, Li, Zhang, Feller, Madayan, Chen, Feuer, Li, Li, Raj, Galler, Shi, Segal, Buchanan, P., Desai, Schneider, Settles, Lin, Nezhurina, Wang, Kowalczyk, Zhao, Satia, Hu, Atef, Chen, Vance, Segato, Jitsev, Dimakis, Merrill, Konwinski, and Schmidt]{Marten_Terminal-Bench_2026}
Ryan Marten, Alex Shaw, Ivan Bercovich, Benedikt Droste, Tommaso Cerruti, Steven Dillmann, Ruiyang Wang, Dariush Wahdany, Allen Hart, Karl Krauth, {ScaleAI}, {Snorkel AI}, {Turing}, {gNucleus AI}, {Boolean AI}, Nicholas Carlini, Shengrui Lyu, Anjiang Wei, Arpandeep Khatua, Bj{\"o}rn Pl{\"u}ster, Chaitanya Dwivedi, Christine Sutcliffe, {Yuming}, David Tivris, Di~Wang, Hui~Wen Goh, Hanwen Xing, Haowei Lin, Irakli Salia, Jaejung Seol, Jiajun Bao, Jialin Ouyang, Junha Park, Liam Walsh, Luyang Kong, Maksim Ivanov, Malte Ubl, Mikhail Liamets, Orfeas Menis, Piotr Migdal, Qingquan Bao, Raj Movva, Roey Ben~Chaim, Namburi Srinath, Sergey Bogdanik, Shubham Yadav, Stephen Benjamin, Tony Kung, Walker Hughes, Xin Lan, Himanshu Gupta, Swaroop Mishra, Chenguang Wang, Hao He, Jianhong Tu, Kyle Montgomery, Zengji Tu, Atharva Naik, David Mortensen, Ivan Zhang, Yash Mathur, Emmy Liu, Karanpartap Singh, Michael Yu, Steven Feng, Varun Gangal, Zhuofu Tao, Sherry Ruan, Jonas Mueller, Joan Cabezas, Justin Bauer, Kevin~Xiang Li,
  Robert Zhang, Aaron Feller, Alec Madayan, Leon Chen, Ben Feuer, Xiangyi Li, Boxuan Li, Harsh Raj, Samuel Galler, Lin Shi, Ivgeni Segal, Kelly Buchanan, Shreyas P., Rishi Desai, Aaron Schneider, Chris Settles, Xiangning Lin, Marianna Nezhurina, Andrew Wang, Micha{\l} Kowalczyk, Jin-Xiang Zhao, Sanyam Satia, Jessie Hu, Sherif Atef, Kobe Chen, Sam Vance, Gian Segato, Jenia Jitsev, Alex Dimakis, Mike Merrill, Andy Konwinski, and Ludwig Schmidt.
\newblock {Terminal-Bench}.
\newblock Software, version v4.1.0, \href{https://github.com/harbor-framework/terminal-bench/tree/v4.1.0}{GitHub}, November 2026.
\newblock URL \url{https://doi.org/10.5281/zenodo.23931164}.

\bibitem[Shao et~al.(2026)Shao, Shen, Yin, Li, Wang, Ivison, Poovendran, Lambert, Xiao, Lewis, tau Yih, Zettlemoyer, and Koh]{shao2026context}
Rulin Shao, Shannon~Zejiang Shen, Junjie~Oscar Yin, Yuetai Li, Minheng Wang, Hamish Ivison, Radha Poovendran, Nathan Lambert, Teng Xiao, Mike Lewis, Wen tau Yih, Luke Zettlemoyer, and Pang~Wei Koh.
\newblock {Context Language Models}.
\newblock arXiv:2609.37725, 2026.
\newblock URL \url{https://arxiv.org/abs/2609.37725}.

\bibitem[{FFmpeg Developers}(2026)]{ffmpeg2026github}
{FFmpeg Developers}.
\newblock {FFmpeg} source repository.
\newblock GitHub repository, \url{https://github.com/FFmpeg/FFmpeg/tree/360a4025fb2582d52d871ea2129d6b659598bb49}, 2026.
\newblock Commit 360a402; accessed: 2026-09-22.

\bibitem[{The PHP Group}(2026)]{php2026github}
{The PHP Group}.
\newblock {PHP} source repository.
\newblock GitHub repository, \url{https://github.com/php/php-src/tree/c8912639008a89a195a258fc8cb924b5763c6766}, 2026.
\newblock Commit c891263; accessed: 2026-09-22.

\bibitem[{GROMACS Development Team}(2026)]{gromacs2026github}
{GROMACS Development Team}.
\newblock {GROMACS} source repository.
\newblock GitHub repository, \url{https://github.com/gromacs/gromacs/tree/665ea4ca703128d057f978d9d2f99871aa816618}, 2026.
\newblock Commit 665ea4c; accessed: 2026-09-22.

\bibitem[{Pandoc Contributors}(2026)]{pandoc2026github}
{Pandoc Contributors}.
\newblock {Pandoc} source repository.
\newblock GitHub repository, \url{https://github.com/jgm/pandoc/tree/5caad90fc44669ced0abdd7a890108a995689a90}, 2026.
\newblock Commit 5caad90; accessed: 2026-09-22.

\bibitem[{Universal Ctags Developers}(2026)]{ctags2026github}
{Universal Ctags Developers}.
\newblock {Universal Ctags} source repository.
\newblock GitHub repository, \url{https://github.com/universal-ctags/ctags/tree/243595eebc1178ac04695524ee5f8356cc28d480}, 2026.
\newblock Commit 243595e; accessed: 2026-09-22.

\bibitem[{GitHub}(2026)]{github_copilot_subagents}
{GitHub}.
\newblock Delegating and parallelizing work with agents.
\newblock \href{https://docs.github.com/en/copilot/concepts/agent-capabilities/choosing-and-delegating-agent-work/delegating-and-parallelizing-work-with-agents}{GitHub Docs, GitHub Copilot CLI}, 2026.
\newblock Accessed 2026-12-15.

\bibitem[Yang et~al.(2024)Yang, Jimenez, Wettig, Lieret, Yao, Narasimhan, and Press]{yang2024sweagent}
John Yang, Carlos~E. Jimenez, Alexander Wettig, Kilian Lieret, Shunyu Yao, Karthik~R. Narasimhan, and Ofir Press.
\newblock {SWE-agent: Agent-Computer Interfaces Enable Automated Software Engineering}.
\newblock In \emph{Advances in Neural Information Processing Systems}, 2024.
\newblock URL \url{https://arxiv.org/abs/2405.15793}.

\bibitem[Zeng et~al.(2026)Zeng, Zhao, Tian, Yang, Dai, Liu, Qiu, Luo, Li, Fu, Castro, Fu, Zhuang, Zhu, and Luo]{zeng2026freehand}
Zezi Zeng, Yuke Zhao, Muzhao Tian, Yifan Yang, Qi~Dai, Bei Liu, Kai Qiu, Zhaoxin Luo, Ji~Li, Rao Fu, Carlos Castro, Shengyu Fu, Bohan Zhuang, Jihua Zhu, and Chong Luo.
\newblock {Freehand}: The bitter lesson comes to agent harnesses.
\newblock \emph{arXiv preprint arXiv:2612.02442}, 2026.

\bibitem[Yao et~al.(2023)Yao, Zhao, Yu, Du, Shafran, Narasimhan, and Cao]{yao2023react}
Shunyu Yao, Jeffrey Zhao, Dian Yu, Nan Du, Izhak Shafran, Karthik Narasimhan, and Yuan Cao.
\newblock {ReAct: Synergizing Reasoning and Acting in Language Models}.
\newblock In \emph{International Conference on Learning Representations}, 2023.
\newblock URL \url{https://openreview.net/forum?id=WE_vluYUL-X}.

\bibitem[Schick et~al.(2023)Schick, Dwivedi-Yu, Dess{\`i}, Raileanu, Lomeli, Zettlemoyer, Cancedda, and Scialom]{schick2023toolformer}
Timo Schick, Jane Dwivedi-Yu, Roberto Dess{\`i}, Roberta Raileanu, Maria Lomeli, Luke Zettlemoyer, Nicola Cancedda, and Thomas Scialom.
\newblock {Toolformer: Language Models Can Teach Themselves to Use Tools}.
\newblock arXiv:2302.04761, 2023.
\newblock URL \url{https://arxiv.org/abs/2302.04761}.

\bibitem[Wang et~al.(2024)Wang, Chen, Yuan, Zhang, Li, Peng, and Ji]{wang2024codeact}
Xingyao Wang, Yangyi Chen, Lifan Yuan, Yizhe Zhang, Yunzhu Li, Hao Peng, and Heng Ji.
\newblock {Executable Code Actions Elicit Better LLM Agents}.
\newblock arXiv:2402.01030, 2024.
\newblock URL \url{https://arxiv.org/abs/2402.01030}.

\bibitem[Packer et~al.(2023)Packer, Wooders, Lin, Fang, Patil, Stoica, and Gonzalez]{packer2023memgpt}
Charles Packer, Sarah Wooders, Kevin Lin, Vivian Fang, Shishir~G. Patil, Ion Stoica, and Joseph~E. Gonzalez.
\newblock {MemGPT: Towards LLMs as Operating Systems}.
\newblock arXiv:2310.08560, 2023.
\newblock URL \url{https://arxiv.org/abs/2310.08560}.

\bibitem[Kim et~al.(2025)Kim, Gu, Park, Park, Schmidgall, Heydari, Yan, Zhang, Zhuang, Malhotra, Liang, Park, Yang, Xu, Du, Patel, Althoff, McDuff, and Liu]{kim2025scaling}
Yubin Kim, Ken Gu, Chanwoo Park, Chunjong Park, Samuel Schmidgall, A.~Ali Heydari, Yao Yan, Zhihan Zhang, Yuchen Zhuang, Mark Malhotra, Paul~Pu Liang, Hae~Won Park, Yuzhe Yang, Xuhai Xu, Yilun Du, Shwetak Patel, Tim Althoff, Daniel McDuff, and Xin Liu.
\newblock {Towards a Science of Scaling Agent Systems}.
\newblock arXiv:2512.08296v1, 2025.
\newblock URL \url{https://arxiv.org/abs/2512.08296v1}.

\bibitem[Winterer et~al.(2026)Winterer, Jon{\'a}{\v{s}}, and Kol{\'a}rik]{winterer2026smtcomp}
Dominik Winterer, Martin Jon{\'a}{\v{s}}, and Tom{\'a}{\v{s}} Kol{\'a}rik.
\newblock {21st International Satisfiability Modulo Theories Competition (SMT-COMP 2026): Rules and Procedures}, 2026.
\newblock URL \url{https://smt-comp.github.io/2026/rules.pdf}.

\end{thebibliography}
\endgroup

\clearpage
\appendix
\section{Implementation and Evaluation Details}
\label{app:implementation}
\subsection{Agent harnesses and resource limits}

\paragraph{Team harness and workspaces.}
Our implementation of SMAT builds on the Agensh harness~\citep{zhan2026agensh},
reusing its shared board and direct messaging infrastructure.
On ProgramBench, we retain Agensh's isolated workspace for each member.
For SWE-sweep and Terminal-Bench 4.1, we implemented a shared workspace for each team.

\paragraph{Copilot CLI.}
We use GitHub Copilot CLI v1.0.70 on ProgramBench and v1.0.114 on
Terminal-Bench 4.1. Both use Copilot's native 272K-token context window
with automatic compaction at 80\% of capacity. We disable native subagents
in SMAT and enable them for the Native Subagents baseline.

\paragraph{SWE-sweep.}
We use mini-swe-agent v2.4.6 and follow the context compaction policy
in the SWE-sweep multi-agent study~\citep{swesweep_multiagent}.
When an agent's context exceeds 100K tokens, it summarizes its history
and continues from that summary.

\paragraph{Settings for replication.}
The harness enforces the caps below, which include retired members.
Within these limits, members decide how to divide the work and when to recruit help.
\begin{center}
\small
\renewcommand{\arraystretch}{1.12}
\begin{tabular*}{\linewidth}{@{\extracolsep{\fill}}lcc@{}}
\toprule
\textbf{Benchmark} & \textbf{Starting team size} & \textbf{Cumulative cap} \\
\midrule
ProgramBench & 4 & 100 \\
SWE-sweep & 2 & 32 \\
Terminal-Bench 4.1 & 1 & 4 \\
\bottomrule
\end{tabular*}
\end{center}

\subsection{Operations available to every member}
\label{app:smat-api}

\textbf{Team structure.}
Every member has the same authority to recruit teammates.
Any active member can also wake a waiting teammate.
Each member decides for itself when to wait or retire (Table~\ref{tab:smat-membership}).

\begin{table}[!htbp]
\centering
\caption{\textbf{Managing team structure.} The recruiter must provide a handoff note and choose
whether the new member inherits the recruiter's conversation history or starts fresh.}
\label{tab:smat-membership}
\small
\setlength{\tabcolsep}{4pt}
\renewcommand{\arraystretch}{1.15}
\begin{tabular}{@{}w{l}{36pt}w{l}{139pt}%
  >{\raggedright\arraybackslash}p{\dimexpr\linewidth-175pt-4\tabcolsep\relax}@{}}
\toprule
\textbf{Action} & \textbf{Example situation} & \textbf{Effect} \\
\midrule
Recruit & A member needs help. & A new peer joins with the same authority. \\
Wait & A feature is not yet ready to test. & The member pauses for a set time unless woken earlier. \\
Wake & The feature is ready to test. & The waiting member resumes with its context intact. \\
Retire & A member has finished its work. & It leaves permanently and releases its open claims. \\
\bottomrule
\end{tabular}
\end{table}

\textbf{Shared context.}
Table~\ref{tab:smat-context} shows how members keep shared knowledge current.
When two members split a task, either can update the claim so new members
can see who is doing what.

\begin{table}[!htbp]
\centering
\caption{\textbf{Managing shared context.} Any member can keep a note current, even after its author retires.}
\label{tab:smat-context}
\small
\setlength{\tabcolsep}{4pt}
\renewcommand{\arraystretch}{1.15}
\begin{tabular}{@{}w{l}{36pt}w{l}{139pt}%
  >{\raggedright\arraybackslash}p{\dimexpr\linewidth-175pt-4\tabcolsep\relax}@{}}
\toprule
\textbf{Action} & \textbf{Example situation} & \textbf{Effect} \\
\midrule
Post & A member finds a failing test. & Teammates can find the failure on the board. \\
Search & A new member looks for the cause. & It can find relevant notes by keyword or type. \\
Edit & A teammate finds the cause. & Later readers see the cause in the original note. \\
Delete & The failure report was a duplicate. & The duplicate no longer appears in searches. \\
\bottomrule
\end{tabular}
\end{table}

\begingroup
\setlength{\parskip}{3pt}
\setlength{\intextsep}{6pt}
\captionsetup{skip=4pt}
\Needspace{8\baselineskip}
\subsection{Task selection on Terminal-Bench 4.1}
\label{app:tb-selection}

We evaluate 56 of the 66 tasks in Terminal-Bench 4.1.
Table~\ref{tab:tb-exclusions} lists the ten exclusions. We explain the two
disputed tasks below.

\begin{table}[!htbp]
\centering
\caption{\textbf{Tasks excluded from Terminal-Bench 4.1 by reason.}}
\label{tab:tb-exclusions}
\newcommand{\tbIssue}[1]{\href{https://github.com/harbor-framework/terminal-bench/issues/#1}{\textcolor[HTML]{214EBA}{\#{}#1}}}
\small
\setlength{\tabcolsep}{4pt}
\renewcommand{\arraystretch}{1.03}
\begin{tabular*}{\linewidth}{@{\extracolsep{\fill}}lclr@{}}
\toprule
\textbf{Reason for exclusion} & \textbf{Count} & \textbf{Task ID} & \textbf{Issue} \\
\midrule
GPU required & 3 & \texttt{fp8-rmsnorm-gemm} & \\
& & \texttt{jax-speedrun-gpu} & \\
& & \texttt{math-eval-grader} & \\
\midrule
Separate safety review required & 4 & \texttt{atrx-vep-crispr} & \\
& & \texttt{formal-crypto} & \\
& & \texttt{kv-live-surgery} & \\
& & \texttt{uefi-bootkit} & \\
\midrule
Bug in the downloaded version & 1 & \texttt{cumulative-layout-shift} & \\
\midrule
Disputed specification or grading & 2 & \texttt{freecad-spring-clip} & \tbIssue{2306} \\
& & \texttt{photonic-waveguide-routing} & \tbIssue{2985} \\
\midrule
\textbf{Total} & \textbf{10} & & \\
\bottomrule
\end{tabular*}
\end{table}

\paragraph{Ambiguous angle reference in FreeCAD.}
The task does not specify whether to measure \texttt{tip\_line\_angle}
from the outer leg or from its normal. The two conventions give the same
geometry at the initial angle of $45^\circ$ but different geometries after
the requested edit.

\paragraph{Clearance near obstacle corners in Photonic.}
The task specifies a minimum Euclidean distance from each obstacle.
The verifier instead expands the obstacle's bounding rectangle along both
axes. Near a corner, it can reject a route that satisfies the stated
distance requirement.

\section{ProgramBench Results in Detail}
\subsection{Progress over time}
\label{app:pb}
\begin{figure}[!htbp]
\centering
\includegraphics[width=.96\linewidth]{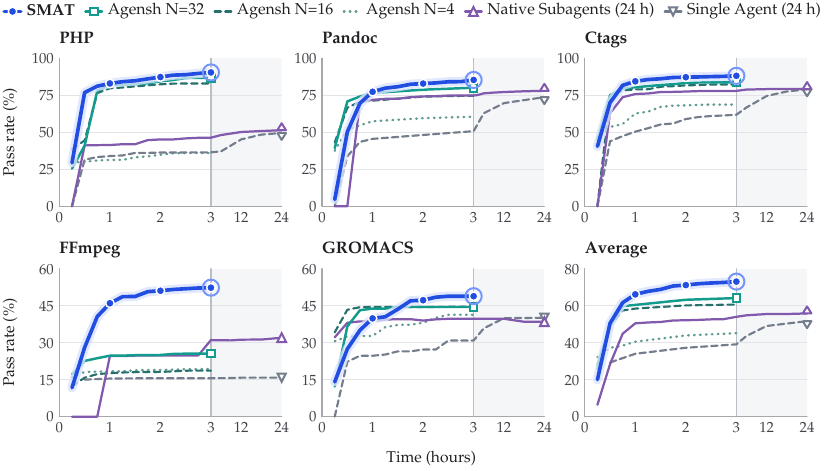}
\caption{\textbf{ProgramBench pass rate versus time.}
For SMAT and Agensh ($N=4,16,32$), we plot pass rates at all available 15-minute checkpoints.
The shaded region compresses hours 3--24.}
\label{fig:pb-time}
\end{figure}

\begin{table}[!ht]
\centering
\caption{\textbf{After 75 minutes, SMAT beats both 24-hour baselines on all five programs at a lower total cost.}
Per-program costs appear in gray.}
\label{tab:pb-75min}
\fontsize{8.6}{10.2}\selectfont
\setlength{\tabcolsep}{0pt}
\renewcommand{\arraystretch}{1.10}
\setlength{\aboverulesep}{1.6pt}
\setlength{\belowrulesep}{1.6pt}
\newcommand{\pair}[2]{\makebox[20pt][r]{#1}\hspace{1.3pt}\makebox[18pt][l]{\fontsize{6.4}{7}\selectfont\textcolor{pbGray}{(\$#2)}}}
\begin{tabular}{w{l}{71pt}w{c}{33pt}w{c}{43pt}w{c}{44pt}w{c}{43pt}w{c}{43pt}w{c}{48pt}w{c}{33pt}w{c}{38pt}}
\toprule
\multirow{2}{*}{\hspace{3pt}\textbf{Method}} &
\multirow{2}{*}{\textbf{Time}} &
\multicolumn{5}{c}{\textbf{Hidden test pass rate} (\%) $\uparrow$} &
\multicolumn{2}{c}{\textbf{Overall}} \\
\cmidrule(l{2pt}r{3pt}){3-7}\cmidrule(l{3pt}r{1pt}){8-9}
& & \textbf{PHP} & \textbf{Pandoc} & \textbf{Ctags} & \textbf{FFmpeg} & \textbf{GROMACS} & \textbf{Avg.} & \textbf{Cost (\$)} \\
\midrule
\hspace{3pt}Single Agent & 24 h & \pair{49.57}{204} & \pair{73.76}{201} & \pair{79.05}{230} & \pair{15.82}{154} & \pair{40.11}{239} & 51.66 & 1,029 \\
\hspace{3pt}Native Subagents & 24 h & \pair{51.42}{254} & \pair{78.04}{252} & \pair{79.23}{312} & \pair{32.03}{197} & \pair{38.49}{353} & 55.84 & 1,368 \\
\rowcolor{pbShade}
\hspace{3pt}\textbf{SMAT} & \textbf{75 min} & \pair{\textbf{84.20}}{174} & \pair{\textbf{79.84}}{150} & \pair{\textbf{85.65}}{180} & \pair{\textbf{48.67}}{193} & \pair{\textbf{40.52}}{69} & \textbf{67.78} & \textbf{765} \\
\bottomrule
\end{tabular}
\end{table}

\Needspace{8\baselineskip}
\subsection{What limited progress on GROMACS?}
\label{app:gromacs}

The hidden tests required the program to read older GROMACS input files
(TPR versions~129 and~110). The task description mentioned neither version,
and the reference program generated only version~138 files.
Lack of support for the two older versions accounted for 526 (83.4\%) of
SMAT's 631 failures (Table~\ref{tab:gromacs-transitions}).

\begin{table}[!ht]
\centering
\caption{SMAT implemented two missing commands (\texttt{chi} and \texttt{dssp}) but passed no additional tests.
In all 25 affected tests, the input file failed the version check before
either command could run.}
\label{tab:gromacs-transitions}
\small
\begin{tabular}{@{}lrr@{}}
\toprule
Test outcome & Minute 150 & Minute 165 \\
\midrule
Command not implemented & 25 & 0 \\
Unsupported input version & 501 & 526 \\
Other failures & 105 & 105 \\
\midrule
Tests passed & 603 & 603 \\
\bottomrule
\end{tabular}
\end{table}

\section{Team Size Dynamics}
\label{app:team-size}

In Figures~\ref{fig:pb-organization} and~\ref{fig:team-size-repositories}--\ref{fig:team-size-terminal-b},
the dashed line counts everyone \emph{on the team}, including members who
have paused their work. The shaded area shows how many are \emph{working}.
We count a member as working during a turn or tool call on ProgramBench
and Terminal-Bench, or during a mini-swe-agent step on SWE-sweep.
This includes time spent waiting for model and tool responses.
We average both counts over time within each interval.

\subsection{How does team size change on ProgramBench and SWE-sweep?}
\label{app:team-size-repositories}

\textbf{ProgramBench.} Figure~\ref{fig:pb-organization} shows all five runs.
We average team size over time for each program, then across the five
programs, giving the 16.5 members reported in Section~\ref{sec:pb-results}.
We multiply the average number of working members
by three hours to get the agent-hours shown above each curve.

\begin{figure}[!htbp]
\centering
\includegraphics[width=\linewidth]{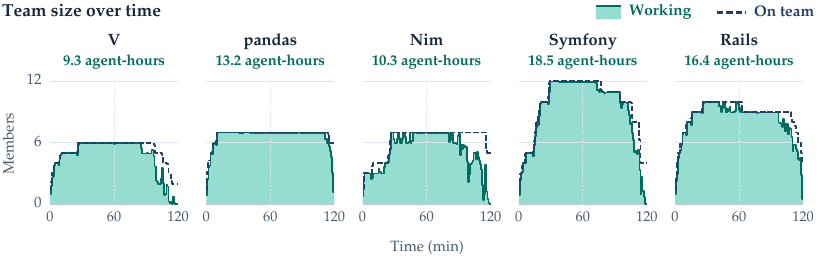}
\caption{\textbf{Team size and concurrent work on SWE-sweep.}
Each step shows a one-minute average. The shaded area gives the total
agent-hours worked in each repository.}
\label{fig:team-size-repositories}
\end{figure}

\textbf{SWE-sweep.} Similar team sizes can mask different levels of activity
(Figure~\ref{fig:team-size-repositories}).
In the final 30 minutes, the pandas team averaged 6.83 members and the Nim team 6.75.
Yet the average number of members working was 6.35 on pandas and only 3.71 on Nim.

\subsection{How does team size change on Terminal-Bench?}
\label{app:team-size-terminal}

Figures~\ref{fig:team-size-terminal-a} and~\ref{fig:team-size-terminal-b}
show how SMAT's team size changed on each of the 56 tasks in one of the
three evaluation rounds.
Below each panel we report the duration in minutes and the mean number of working agents.

\begin{figure}[!htbp]
\centering
\includegraphics[width=\linewidth]{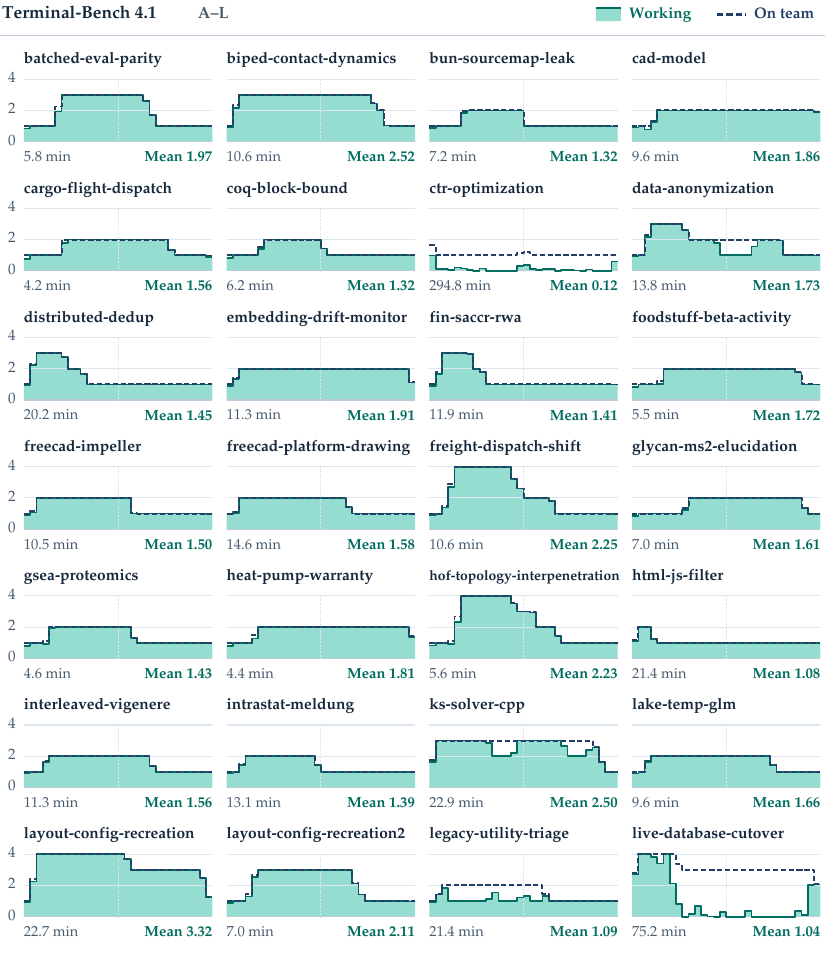}
\caption{\textbf{Terminal-Bench team sizes, A--L.}
The dashed line counts all members on the team, including those waiting.
The shaded area shows how many were working.}
\label{fig:team-size-terminal-a}
\end{figure}

\begin{figure}[!htbp]
\centering
\includegraphics[width=\linewidth]{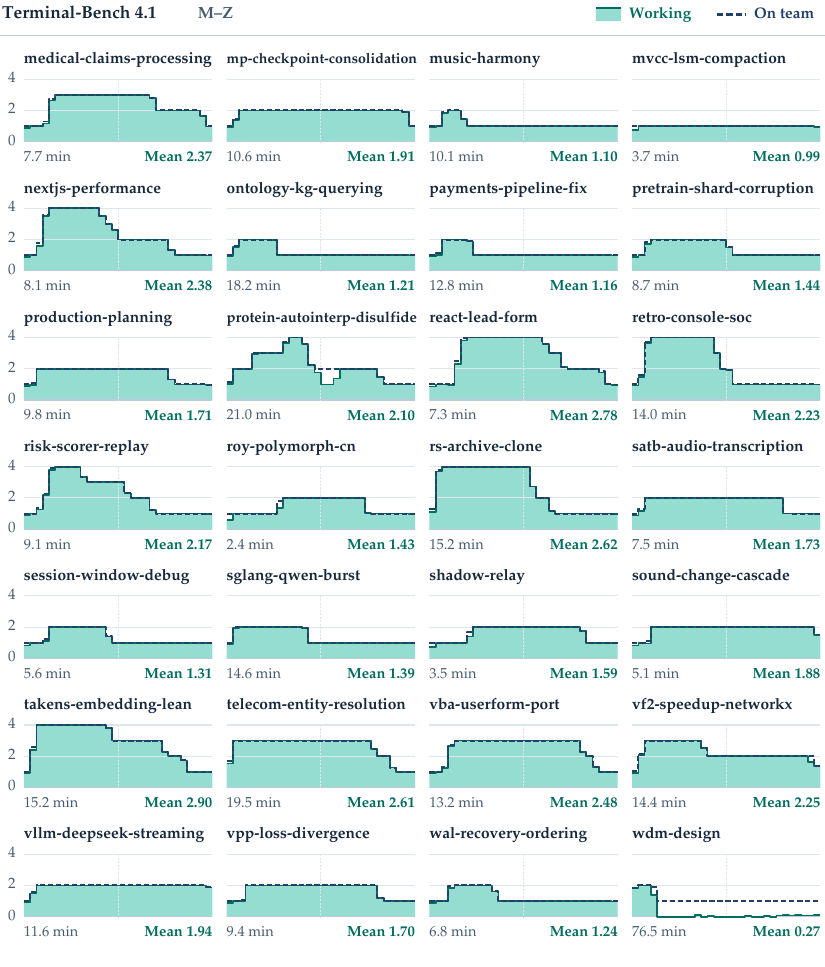}
\caption{\textbf{Terminal-Bench team sizes, M--Z.}
As in Figure~\ref{fig:team-size-terminal-a}, each panel spans one run.}
\label{fig:team-size-terminal-b}
\end{figure}

\endgroup
\clearpage
\begingroup
\setlength{\intextsep}{7pt plus 1pt minus 1pt}
\setlength{\parskip}{3pt plus 1pt minus 1pt}
\captionsetup{skip=4pt}
\section{Building an SMT Solver from Scratch}
\label{app:smt-solver}

\subsection{Experimental Setup and Results}
\label{app:smt-evaluation}

\textbf{Building the solver.}
We ran \mbox{GPT-6.3 Astra} through the GitHub Copilot CLI with \texttt{high} reasoning effort.
For the SMT Solver Challenge, we asked SMAT to build a single solver for all five tracks of SMT-COMP 2026.
The team in Figure~\ref{fig:smat-collective-intelligence} started with one agent and an empty repository.
Members could consult public problems and documentation offline.
They had no access to the list of problems selected for scoring, reference solvers or their source code.

We encouraged members to recruit help and set no target team size.
We allowed up to 512 members in total, with at most 256 active at the same time.
The team had a shared three-hour deadline from the start.
The run cost USD~4,595.80 at list prices.

\textbf{Local evaluation.}
We compared SMAT's solver with the winner of each track in the
\href{https://smt-comp.github.io/2026/results/}{Best Overall rankings} (Parallel Performance column).
\href{https://zenodo.org/records/20571963}{Bitwuzllob} won the Parallel track and
\href{https://zenodo.org/records/20631919}{cvc5} won the other four.
We could not reproduce the competition's hardware and time limits.
We therefore ran SMAT's solver and the winning submissions on our machine with identical
inputs, resource limits and checkers. We removed answer labels and renamed symbols before each run.
We scored Single Query and Parallel using the competition's recorded answers, including those inferred during the event.
We summed the weighted scores across divisions within each track, following the official Best Overall rules~\citep{winterer2026smtcomp}.

\textbf{Hardware.}
Our machine had two AMD EPYC 7662 processors (128 physical cores in total) and 512\,GiB of DDR4-3200 memory.
We limited each evaluation batch to 112 physical cores and 380\,GiB of memory with swap disabled.

\textbf{Per-input limits.}
On four tracks, each solver could use four logical CPUs (one on each of four physical cores) and 30.72\,GB of memory per input.
On the Parallel track, each solver could use 16 physical cores and 64\,GiB per input.
The 10-second limit per input included startup and covered the entire script on the Incremental track.
Each certificate checker had a separate 30-second limit.

\textbf{Correctness.}
Across all 103,768 inputs, our evaluation detected no incorrect answers or invalid certificates from SMAT's solver.
Independent checkers validated 24,132 unsat cores and 18,627 models.
Only validated certificates earned credit.

\begin{table}[!ht]
\centering
\caption{\textbf{SMT-COMP 2026 track scores.}
On the left, both solvers ran on our machine under identical conditions.
On the right, we compare SMAT's local scores with the published winning scores.
Bitwuzllob entered only the bit-vector division of Parallel.
We scored SMAT on those 52 inputs (left) and on all 400 inputs across six divisions (right).}
\label{tab:smt-tracks}
\small
\setlength{\tabcolsep}{3pt}
\renewcommand{\arraystretch}{1.06}
\begin{tabular*}{\linewidth}{@{\extracolsep{\fill}}llrrrrr@{}}
\toprule
 & & & \multicolumn{2}{c}{Our machine (10 s)} & \multicolumn{2}{c}{Official winner vs. local SMAT} \\
\cmidrule(lr){4-5}\cmidrule(l){6-7}
Track & Solver & Inputs & Winner & SMAT & Winner (1,200 s) & SMAT (10 s) \\
\midrule
Single Query     & cvc5       & 45,821 & 26.1933 & \textbf{48.9372} & 40.3731 & \textbf{48.9372} \\
Unsat Core       & cvc5       & 27,728 & 15.5727 & \textbf{50.4600} & 26.3034 & \textbf{50.4600} \\
Model Validation & cvc5       & 19,094 & 21.7960 & \textbf{36.6176} & 28.2627 & \textbf{36.6176} \\
Parallel         & Bitwuzllob & 52\,/\,400 &  0.0006 & \textbf{0.6099}  &  0.6498 & \textbf{3.3707}  \\
Incremental      & cvc5       & 10,725 & 10.8326 & \textbf{17.1723} & \textbf{40.3808} & 17.1723 \\
\bottomrule
\end{tabular*}
\end{table}

\textbf{In our local evaluation, a single SMAT solver outscored the SMT-COMP 2026 winners on all five tracks}
(Table~\ref{tab:smt-tracks}). Across 69 shared divisions, SMAT won 65, tied four and lost none.

SMAT's local scores also exceeded four of the five published winning scores.
The exception was Incremental, where the competition allowed up to 1,200 seconds
per script compared with 10 seconds on our machine.
Only the lead over the published Single Query score depended on counting inferred answers.

\clearpage
\subsection{How the Team Evolved}
\label{app:smt-coordination}

\textbf{One-third of the team members recruited others.}
The team grew from one agent to 150 members (Figure~\ref{fig:smt-tree}).
A1 recruited 14 teammates to work on different parts of the solver.
Another 49 members recruited the remaining 135.

\begin{figure}[!ht]
\centering
\includegraphics[width=\linewidth]{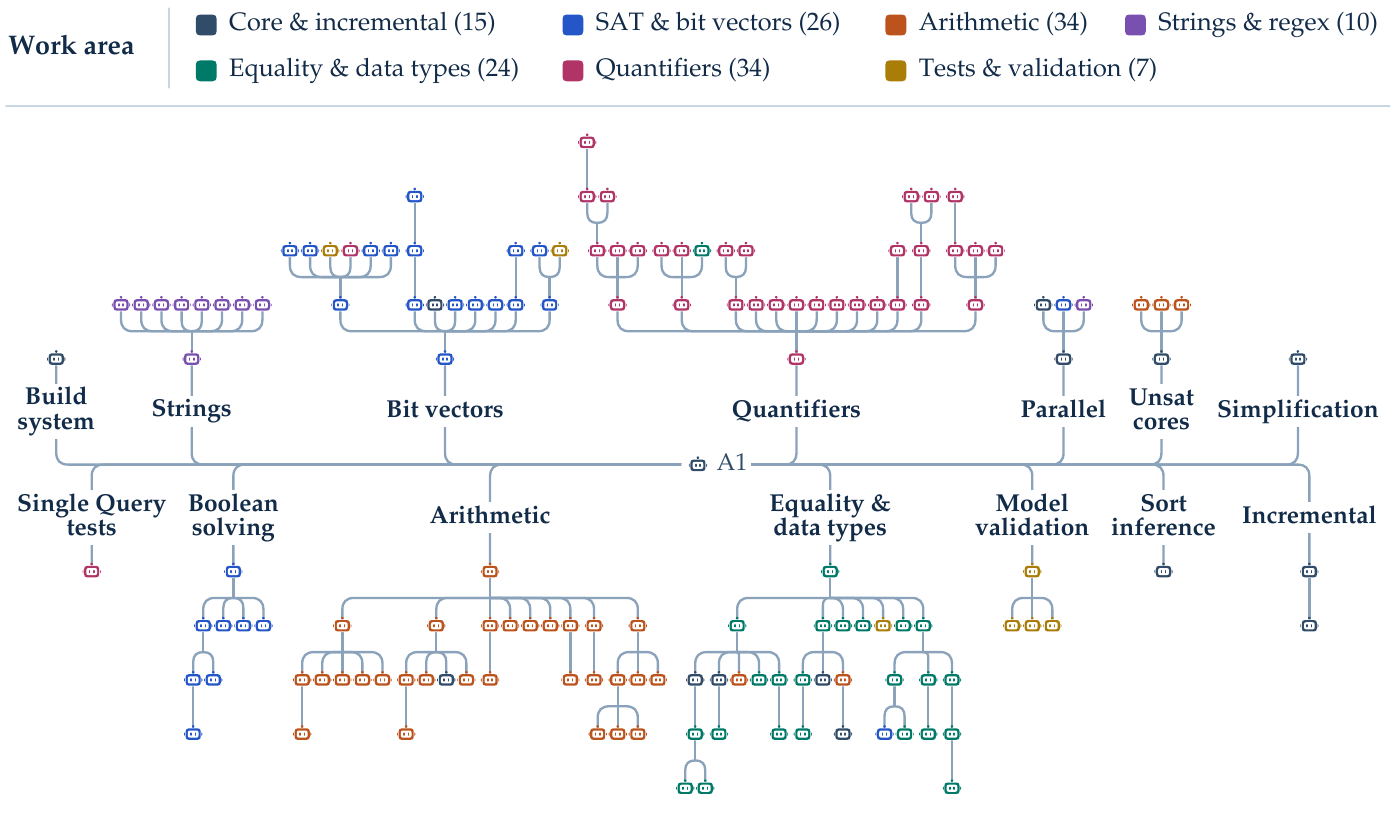}
\caption{\textbf{Overview of the SMT solver team structure.}
Lines show who recruited whom. Each branch label shows the task A1 described
in its handoff note to the first member of that branch.
Colors show each member's main area of work, based on merged pull requests (PRs).
Numbers in parentheses count members in each area.
Members could take on work in another branch.}
\label{fig:smt-tree}
\end{figure}

A100 recruited A144 to test the quantifier solver. After merging its tests, A144
found three unanswered queries in a public script and offered to help A14 in the
data types branch. A14 invited A144 to edit the incremental solver directly.
With A144's change, the solver answered all 621 labeled queries across 139 public
test scripts correctly.

The number of active members peaked at 147 after 18 minutes and 13 seconds
(Figure~\ref{fig:smat-collective-intelligence}). By the end of the first hour, 93 members
had retired. Their PRs still accounted for 47.1\% of the final solver: 58,820 of
124,998 lines of source code, including comments and blank lines.

At minute~90, 11 of the 26 members still on the team were waiting. One of them,
A67, returned three minutes later and contributed four of the final 49 merged PRs.
Another, A28, returned at minute~170 and used the shared board to verify that its
clean build matched those of A1 and A45 byte for byte.

\Needspace{10\baselineskip}
\subsection{Collaboration Across Time}
\label{app:smt-across-time}

\textbf{Two members collaborated without ever being active at the same time.}
A34 built a finite model finder and told A5 that formulas involving data types
such as lists remained out of reach. Less than two minutes after A34 retired,
A5 recruited A150 to work on recursive functions over these data types
(Figure~\ref{fig:smt-lifetimes}). While testing other data types, A150
discovered a way to reuse A34's code.

\Needspace{.87\textheight}
On a public test about a stream processor, the solver returned \texttt{unknown}
with a ten-second limit. The input described records, which A34's search procedure could not handle directly.
A150 read the code and translated the rules for records into equations that the
procedure already understood. For example, taking a record apart and rebuilding
it from its fields must give back the same record. A150's new module passed the
translated problem to A34's procedure.

With this change, the solver correctly answered \texttt{sat} on the same test
in 0.033 seconds under a one-second limit.
A150 set both time limits, using the shorter one for a quick regression test on two cases.
The team merged the change just before the end of the first hour.
This was a development test, separate from the scores in Table~\ref{tab:smt-tracks}.

\begin{figure}[!ht]
\centering
\includegraphics[width=\linewidth]{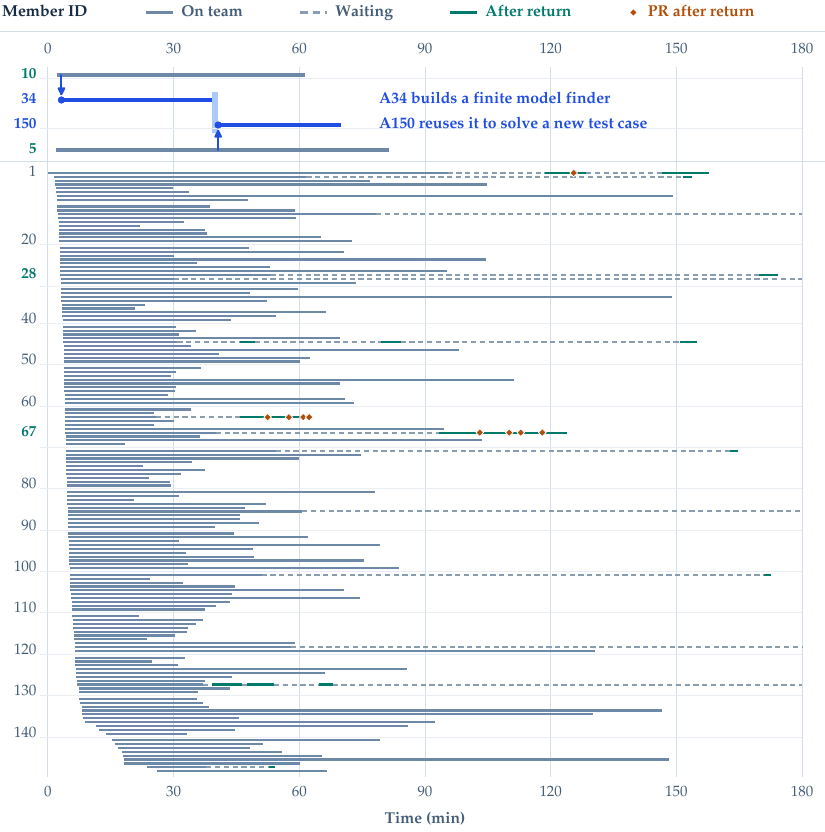}
\caption{\textbf{Life cycle for all members in the team.} Each row follows one member
from entry to retirement or the deadline. The arrows in the top four rows show
when A10 recruited A34 and when A5 recruited A150. The shaded gap separates A34's retirement from A150's arrival.}
\label{fig:smt-lifetimes}
\end{figure}
\par\endgroup

\par\endgroup
\end{document}